\documentclass[acmlarge]{acmart}
\usepackage{amsmath}
\AtBeginDocument{%
  }
\acmJournal{IMWUT}
\acmDOI{}

\setcopyright{none}
\usepackage{adjustbox}
\usepackage{array}
\usepackage{booktabs}
\usepackage{tabularx}
\usepackage{multirow}
\usepackage{makecell}
\usepackage{graphicx}
\usepackage{longtable}
\usepackage{subcaption}
\usepackage[table]{xcolor}
\usepackage{hhline}
\usepackage{pgf}
\usepackage{siunitx}

\usepackage{booktabs,multirow,xcolor}

\definecolor{HHUp}{HTML}{009900}
\definecolor{HHDown}{HTML}{FF0000}
\definecolor{HHNeutral}{HTML}{444444}
\definecolor{HHGroupText}{HTML}{111111}

\newcommand{\HHGroup}[1]{\color{HHGroupText}\bfseries\itshape #1}
\newcommand{\HHDelta}[3]{\mbox{#1\kern0.8pt{\fontsize{7.4}{8.0}\selectfont\textcolor{#3}{[\ensuremath{#2}]}}}}
\newcommand{\HHDirection}[2]{\mbox{#1\kern1.0pt{\fontsize{7.4}{8.0}\selectfont\textcolor{HHNeutral}{\ensuremath{#2}}}}}

\colorlet{RPUp}{HHUp}
\colorlet{RPDown}{HHDown}
\colorlet{RPNeutral}{HHNeutral}

\newcommand{\RPGroup}[1]{{\bfseries\itshape #1}}
\newcommand{\RPBest}[1]{\textbf{#1}}

\newlength{\RPValueWidth}
\newlength{\RPDeltaWidth}
\newlength{\RPFieldWidth}
\newcommand{\RPValue}[1]{%
  \makebox[\linewidth][c]{%
    \makebox[\RPFieldWidth][l]{%
      \makebox[\RPValueWidth][c]{#1}}}}

\newcommand{\RPHead}[1]{\RPValue{\textbf{#1}}}

\newcommand{\RPChange}[3]{%
  \makebox[\linewidth][c]{%
    \makebox[\RPFieldWidth][l]{%
      \makebox[\RPValueWidth][c]{#1}%
      \kern1.2pt%
      \makebox[\RPDeltaWidth][l]{%
        {\fontsize{8.0}{8.8}\selectfont
         \textcolor{#3}{[\ensuremath{#2}]}}}}}}

\newcommand{\OHMetricHead}[3]{%
  {\fontsize{8.7}{10.5}\selectfont
   \shortstack{\textbf{#1}\\\textbf{#2}\\\textbf{#3}}}%
}

\DeclareSIUnit{\dBm}{dBm}
\DeclareSIUnit{\Mbps}{Mbps}

\definecolor{accpink}{RGB}{252,221,221}
\newlength{\accbarwidth}
\newlength{\accbarpad}
\newcolumntype{L}[1]{%
  >{\raggedright\arraybackslash}p{#1}}

\newcolumntype{C}[1]{%
  >{\centering\arraybackslash}p{#1}}

\newcolumntype{Y}{%
  >{\raggedright\arraybackslash}X}

\begin{document}

\title{HandoffHarness: Adaptive Task Recovery Across Human–Agent Handoffs on Mobile Devices}

\author{Ruiqi Wang}
\email{ruiqwang@um.cityu.edu.hk}
\affiliation{%
  \institution{City University of Hong Kong}
  \city{Hong Kong}
  \country{China}}
\author{Shengzhe Lyu}
\email{shengzhe.lyu@my.cityu.edu.hk}
\affiliation{%
  \institution{City University of Hong Kong}
  \city{Hong Kong}
  \country{China}}
\author{Chensheng Ling}
\email{202421011307@std.uestc.edu}
\affiliation{%
  \institution{University of Electronic Science and Technology of China}
  \city{Chengdu}
  \country{China}}
\author{Weitao Xu}
\correspondingauthor
\email{weitaoxu@cityu.edu.hk}
\affiliation{%
  \institution{City University of Hong Kong}
  \city{Hong Kong}
  \country{China}}

\renewcommand{\shortauthors}{Wang et al.}

\begin{abstract}
Mobile graphical user interface (GUI) agents can autonomously perform multistep tasks on personal smartphones.
During task execution, however, users may temporarily take control and alter the task state without the agent’s knowledge, even though their original goal remains unchanged. 
Consequently, even an agent that makes no execution errors may repeat completed steps, leave task requirements unmet, or overwrite user edits when it directly resumes execution. 
How mobile GUI agents can reassess task progress after such takeovers and fulfill the original request while preserving permitted user edits remains largely unexplored.
To systematically investigate this problem, we introduce HandoffBench, a benchmark comprising 200 task instances across 18 mobile apps and five types of user takeover. 
Using HandoffBench, we evaluate the impact of user takeovers on the task execution performance of 13 GUI agents.
Compared with uninterrupted execution, direct resumption after a takeover results in lower task success rates across all 13 agents, with absolute declines of up to 20.63\%.
Motivated by these findings, we introduce HandoffHarness, a runtime framework that decouples recovery planning from GUI execution. 
Its planner reassesses task progress using pre-takeover records and current observations. 
The GUI agent resumes its native execution loop with a fresh interaction history and an explicit subgoal specifying the remaining work and user edits to preserve.
We evaluate HandoffHarness against three baselines on HandoffBench. 
It outperforms direct resumption across all 13 agents, raising the aggregate recovery rate from 57.48\% to 68.15\%. 
To assess its practical feasibility, we develop an Android prototype of HandoffHarness and evaluate its recovery performance and overhead on four smartphones.
Enabling HandoffHarness increases task success rates from 30.00\% to 41.88\% with modest additional on-device resource consumption. 
A user study with ten participants further examines users' recovery experiences and everyday takeover needs.
HandoffHarness received higher ratings for task resumption and edit preservation, and seven of ten participants preferred having it enabled.
Our work takes the first step toward enabling mobile GUI agents to reliably resume tasks after unobserved user takeovers in everyday smartphone use.
\end{abstract}

\ccsdesc[500]{Human-centered computing~Ubiquitous and mobile computing}
\ccsdesc[500]{Computing methodologies~Intelligent agents}
\ccsdesc[300]{Human-centered computing~Human computer interaction (HCI)}

\keywords{Mobile GUI Agents, Human--Agent Handoffs, User Takeover, Task Recovery}


\maketitle

\section{Introduction}
Advances in multimodal large language models have enabled mobile graphical user interface (GUI) agents to autonomously perform multistep tasks by interpreting natural language instructions and interacting with mobile apps~\cite{Zhang2025AppAgent,Qin2025UITARS,Tian2026AgentProg}. 
During task execution, these agents typically require continuous access to the device’s foreground interface.
On a personal smartphone, however, uninterrupted foreground execution may conflict with users' need to access their devices for other activities~\cite{Kim2026AgentLens}. 
While a task is underway, users may temporarily take control to enter information, correct an entry, or complete part of the delegated task themselves~\cite{Zhou2026QwenUIAgent,Liu2025MobiMem}.
When users return control to the agent, they may still expect it to fulfill the original request. 
Without a record of what users did during the takeover, however, the agent may mistakenly conclude that the task is complete or overwrite their edits when resuming execution.

\begin{figure}
    \centering
    \includegraphics[width=1\linewidth]{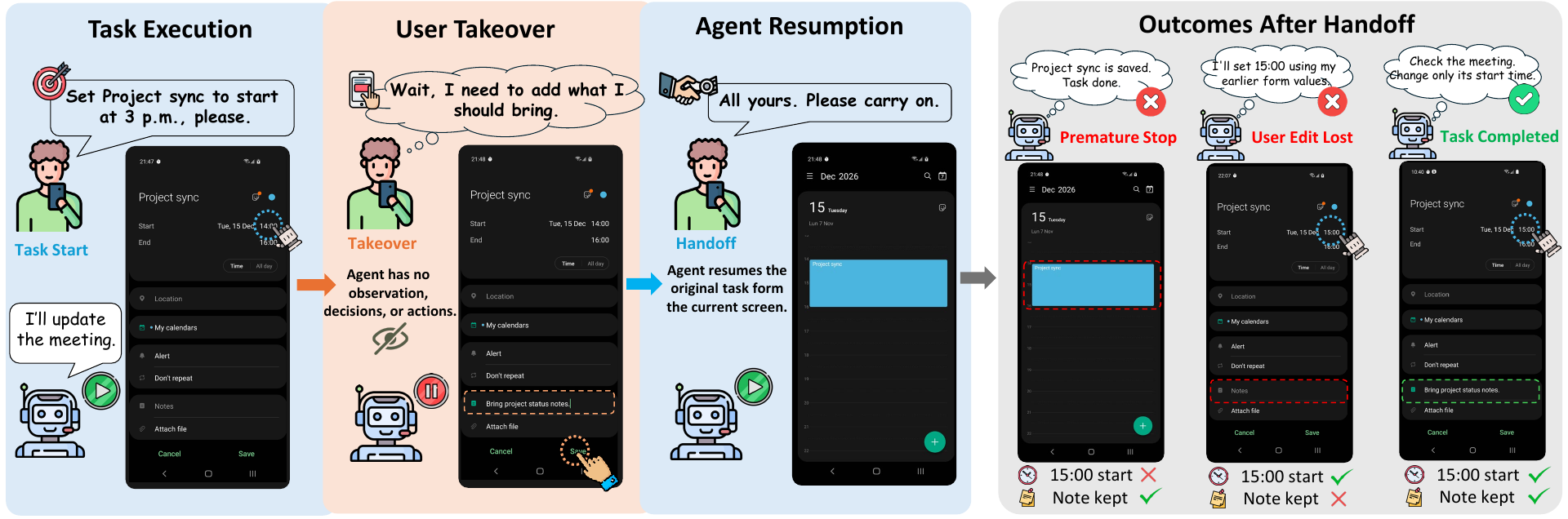}
    \caption{An illustrative example of user takeover and task recovery in a mobile calendar app. The user takes control to add a meeting note without the agent observing the edit. Successful recovery requires the agent to reschedule the meeting from 14:00 to 15:00 while preserving the user’s note.}
    \label{fig:example}
\end{figure}

Consider the calendar task illustrated in Fig.~\ref{fig:example}. 
A meeting titled \textit{Project sync} is initially scheduled for 2~p.m.
The user instructs the GUI agent, ``\textit{Set Project sync to start at 3~p.m., please.}''
While the agent is editing the event, the user takes over, adds a note, saves the event, and returns to the calendar view before handing control back. During the takeover, the agent can neither observe nor control the device, and it receives no record of the user's actions afterward. The calendar view alone may reveal neither the exact start time nor the newly added note. The agent may mistake a saved event for a rescheduled one and stop prematurely. Alternatively, it may correctly update the start time but overwrite the user's note by reusing the form contents from before the takeover. Therefore, how can a mobile GUI agent determine what remains to be done after a user takeover and fulfill the original request while preserving permitted user edits?

The uncertainty illustrated in Fig.~\ref{fig:example} depends in part on what the agent knows about the user's intervention. 
Prior work has explored how users can guide GUI agents through explicit feedback and plan revisions~\cite{Venkatesan2026Plover,Lin2026PRIMA}, as well as how agents can request user takeover for specific steps~\cite{Zhou2026QwenUIAgent}. 
CowPilot~\cite{Huq2025CowPilot} incorporates users' browser actions into the agent's interaction history, while MobiMem~\cite{Liu2025MobiMem} integrates user corrections into subsequent planning on mobile devices. 
Access to such interaction traces, however, may be restricted for privacy reasons. On personal smartphones, recording screen contents and user interactions can expose sensitive information unrelated to the delegated task~\cite{Li2020PrivacyPreserving,Shen2026CAPED}. 
Commercial agents such as OpenAI's Operator and Microsoft's Copilot Tasks restrict screenshot collection during user takeovers~\cite{OpenAI2025Operator,Microsoft2026CopilotTasks}. 
Similarly, Open-AutoGLM's default implementation suspends its observation loop during manual takeover and resumes with a fresh screenshot without receiving a trace of the user's actions~\cite{ZhipuAI2026OpenAutoGLM}. 
While prior research has examined recovery from agent-induced errors~\cite{Lim2026AndroidFlux}, user takeovers can alter task progress even when the agent has made no error. 
Users may complete outstanding steps, undo previous work, or introduce additional edits. How mobile GUI agents can account for these unobserved changes while fulfilling the original request and preserving permitted user edits remains unexplored. 
Recovering under these conditions poses three technical challenges.

\begin{itemize}
    \item \textbf{Challenge 1: Reassessing Task Progress with Incomplete Evidence.} The agent’s execution history records its actions before the takeover, but their effects may no longer hold. Users may have undone previous work or completed outstanding steps. Meanwhile, the current screen often reveals only a fraction of the underlying task state~\cite{Tian2026AgentProg}. In Fig.~\ref{fig:example}, for instance, seeing the saved meeting on the calendar does not confirm that its start time has been updated to 3 p.m. The agent must reconcile potentially outdated history with limited current observations to determine what has been accomplished and what remains to be done.
    \item \textbf{Challenge 2: Fulfilling the Original Task while Preserving User Edits.} Continuing from the next planned action may leave requirements unmet if the user has reversed earlier progress. Reusing previously entered content, on the other hand, risks overwriting user edits. In Fig.~\ref{fig:example}, the agent must update the meeting time and save the changes without erasing the newly added note. Recovery therefore requires the agent to account for both the remaining task requirements and the preservation of permitted user edits throughout subsequent execution.
    \item  \textbf{Challenge 3: Balancing Recovery Correctness and Execution Efficiency.} Resolving uncertainty about task progress may require navigating to additional screens and inspecting previously saved content. For GUI agents that make decisions one step at a time, these additional interactions can increase inference latency~\cite{Wen2025AutoDroidV2}. Conversely, acting on insufficient evidence may lead to incorrect or redundant operations. The challenge lies in determining when the available evidence is sufficient to proceed and when further verification is warranted, while minimizing unnecessary GUI interactions.
\end{itemize}

\begin{figure}
    \centering
    \includegraphics[width=0.9\linewidth]{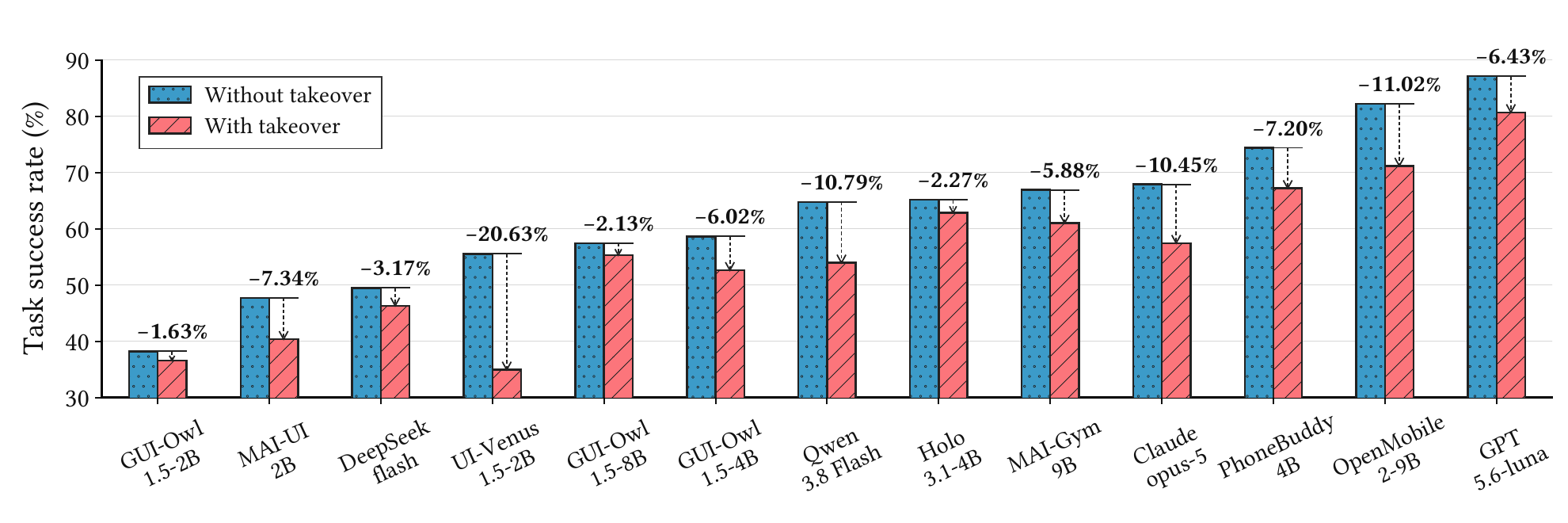}
    \caption{Task success rates of 13 mobile GUI agents on HandoffBench with and without user takeover. Agents resume execution directly upon regaining control. The annotations above each pair of bars indicate the absolute change in task success rate compared with uninterrupted execution.}
    \label{fig:takeover_impact}
\end{figure}

To assess how well existing mobile GUI agents address these challenges, we introduce \textbf{HandoffBench}, a benchmark comprising 200 task instances across 18 mobile apps and 5 types of user takeover. HandoffBench reproduces takeovers through scripted actions, conceals the intervening actions and screen contents from the agent, and independently evaluates whether the final state satisfies the original task requirements and preserves permitted user edits. Using HandoffBench, we evaluated nine specialized GUI models and four commercial models under uninterrupted execution and user takeover, with agents resuming execution directly upon regaining control. As shown in Fig.~\ref{fig:takeover_impact}, task success rates declined across both model groups. Four models experienced absolute declines exceeding 10\%, with the largest drop reaching 20.63\% for UI-Venus-1.5-2B~\cite{VenusTeam2026UIVenus15}. Even for GPT-5.6-luna~\cite{OpenAI2026GPT56}, the strongest performer under uninterrupted execution, its success rate falls from 87.14\% to 80.71\%. These findings suggest that strong autonomous execution capabilities alone are insufficient to ensure reliable task recovery, motivating explicit support for reassessing task progress after user takeover.

Motivated by these findings, we introduce \textbf{HandoffHarness}, a runtime framework for task recovery after user takeover.
Pre-takeover execution history provides valuable evidence for reassessing task progress, yet it may mislead subsequent GUI execution when the task state changes.
HandoffHarness therefore employs \textit{Context Isolation} to separate the evidence used for recovery planning from the interaction history used for GUI execution. 
This allows the Recovery Planner to reassess task progress using pre-takeover records and current observations while mitigating the influence of outdated context on subsequent actions.
To guide the GUI agent in completing the remaining work while preserving permitted user edits, HandoffHarness employs \textit{Subgoal Delivery} to supplement the original request with explicit guidance on the remaining work and the user edits to preserve.
Finally, to balance recovery correctness and execution efficiency, HandoffHarness adopts \textit{Adaptive Recovery Branch Selection}, allowing the Recovery Planner to request additional verification only when the available evidence is insufficient to determine the remaining work or when task completion requires confirmation.
Across all 13 GUI agents evaluated on HandoffBench, HandoffHarness outperforms direct resumption, raising the aggregate recovery rate from 57.48\% to 68.15\% with an average of 0.28 additional GUI decisions per task after handoff. 
The recovery gains exceed 10 percentage points for six agents, reaching 21.21 percentage points for UI-Venus-1.5-2B, 18.35 for Qwen3.8-Flash~\cite{QwenTeam2026Qwen38FlashNext}, and 17.35 for Holo-3.1-4B~\cite{HCompany2026Holo31}. 
Furthermore, in tests on four smartphones, enabling HandoffHarness raises task success rates by 5 to 20 percentage points.

Our contributions are summarized as follows:
\begin{itemize}
    \item We formulate the problem of task recovery for mobile GUI agents when user takeovers may alter task progress without exposing the intervening user actions to the agent. We introduce HandoffBench, a reproducible benchmark comprising 200 task instances across 18 mobile apps and five takeover types, with independent evaluation of task completion and user edit preservation.

    \item We develop HandoffHarness, a runtime framework that decouples recovery planning from GUI execution to leverage pre-takeover evidence while mitigating the influence of outdated interaction history. Through adaptive verification, context isolation, and subgoal delivery, HandoffHarness guides the GUI agent to complete the remaining work while preserving permitted user edits.

    \item We demonstrate HandoffHarness's effectiveness across 13 GUI agents, including commercial general-purpose models and open-source GUI-specialized models. 
    Through ablation and comparative studies, we investigate how its key mechanisms affect recovery performance and cost. 
    We further develop an Android prototype and evaluate its recovery performance and deployment overhead on four different smartphones. 
    A user study with ten participants examines users' perceptions of recovery quality and their task resumption needs during everyday smartphone use.
\end{itemize}

\section{HandoffHarness Design}
\subsection{Overview}
\begin{figure}
    \centering
    \includegraphics[width=1\linewidth]{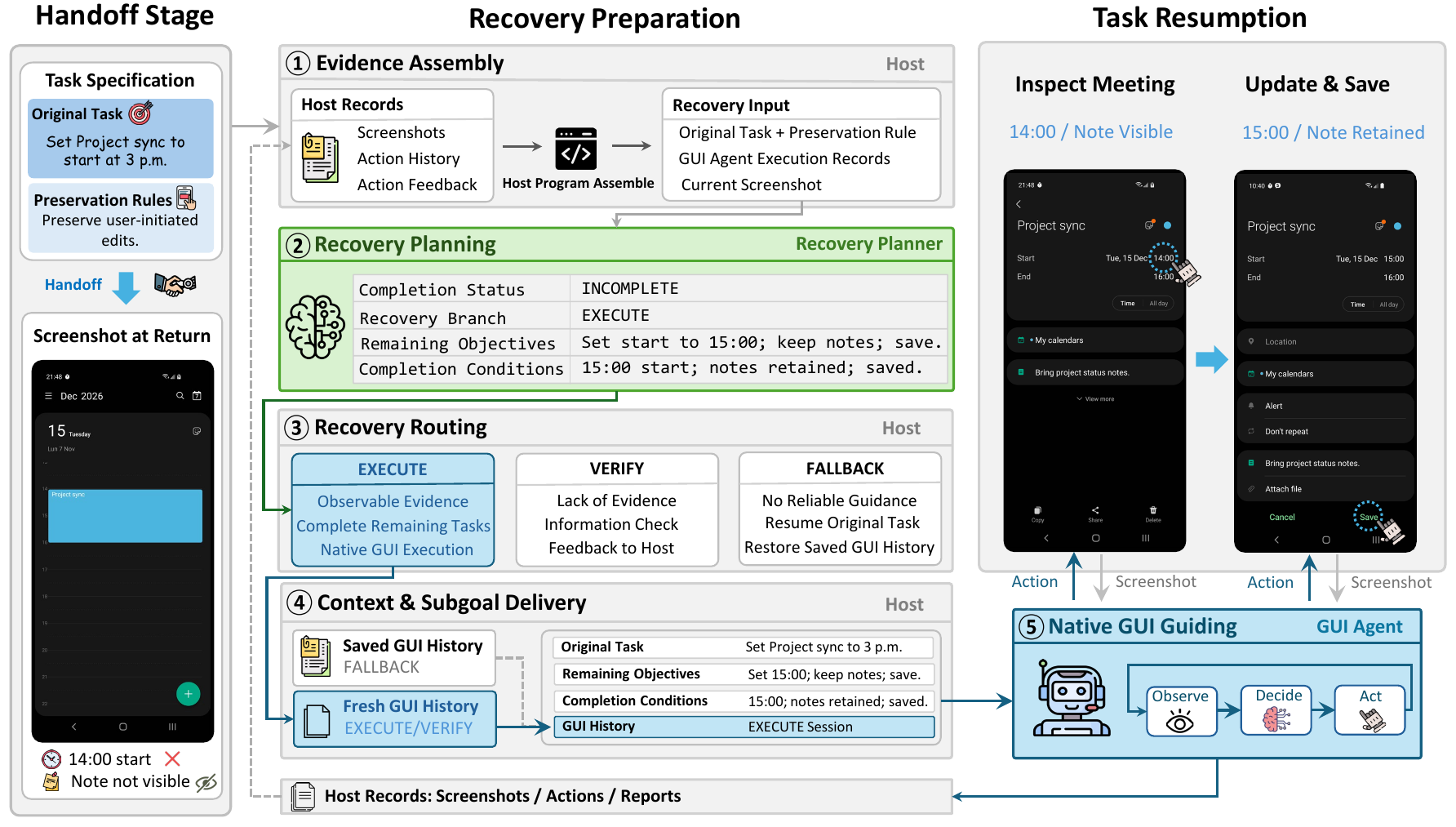}
    \caption{Overview of HandoffHarness, illustrated with the calendar task in Fig.~\ref{fig:example}. Upon control handoff, the Host assembles recovery evidence from the original task specification, preservation rules, the GUI Agent’s execution records, and the current screenshot. The Recovery Planner assesses task progress and generates structured recovery guidance. Based on this guidance, the Host coordinates recovery through one of three branches and manages the interaction context accordingly. In the highlighted \textsc{execute} branch, the Host delivers the remaining objective and completion conditions to the GUI Agent with a fresh interaction history. The GUI Agent then autonomously inspects the meeting, updates its start time to 15:00, and saves the changes while preserving the user’s note.}
    \label{fig:overall_framework}
\end{figure}

HandoffHarness is a runtime framework that supports task recovery for mobile GUI agents after a user takeover. An agent’s execution history provides valuable evidence for reassessing task progress, yet carrying that history forward unchanged may lead the agent to act on outdated assumptions. HandoffHarness therefore manages the evidence used for recovery planning separately from the interaction history used for GUI execution. During recovery preparation, the framework provides task-level guidance on the remaining work and applicable preservation requirements, leaving the GUI agent to select and execute individual actions through its native interaction protocol.
As illustrated in Fig.~\ref{fig:overall_framework}, HandoffHarness comprises three components. The Recovery Planner (hereafter, Planner) assesses task progress, selects a recovery branch, and specifies the objective and observable completion conditions for the current stage. The Host serves as the runtime controller, organizing execution evidence, validating the Planner’s output against the recovery protocol, and managing the execution context. The GUI Agent interacts directly with the device, autonomously selecting and performing GUI actions and returning observations and execution feedback to the Host.

Fig.~\ref{fig:overall_framework} illustrates the five-step recovery workflow using the calendar task introduced in Fig.~\ref{fig:example} as an example. 
When the user returns control, the Host assembles the original request and preservation rules, the agent's execution records, and the current observation (Step~1). 
The Planner uses this information to generate structured recovery guidance (Step~2). 
The Host then routes the task to one of three branches (Step~3): executing the remaining work (\textsc{execute}), gathering additional information or confirming task completion (\textsc{verify}), or resuming the original task without further planning guidance (\textsc{fallback}). 
The Host configures the interaction context and delivers the applicable stage-specific guidance alongside the original request (Step~4). 
The GUI Agent then proceeds through its native observe--decide--act loop (Step~5). Information gathered during verification can inform subsequent recovery planning, whereas execution proceeds without further Planner intervention once the agent enters \textsc{execute} or \textsc{fallback}.
In the following subsections, we detail how HandoffHarness assembles evidence for recovery planning, adaptively selects recovery branches, and guides subsequent GUI execution through context isolation and subgoal delivery.

\subsection{Evidence Assembly and Recovery Planning}
\begin{table}[t]
\centering
\caption{Structured recovery guidance generated by the Recovery Planner at invocation $r$. The first two fields describe the estimated task status and the selected recovery branch, while the remaining fields guide the GUI agent in achieving and assessing the current stage objective.}
\label{tab:recovery_guidance}
\begingroup
\fontsize{9.2}{11.4}\selectfont
\setlength{\tabcolsep}{6pt}
\renewcommand{\arraystretch}{1.43}
\setlength{\aboverulesep}{0pt}
\setlength{\belowrulesep}{0pt}
\setlength{\arrayrulewidth}{0.3pt}

\begin{tabularx}{0.96\linewidth}{
  @{}l|
  c|
  >{\raggedright\arraybackslash}X@{}
}
\toprule

\textbf{Output Field}
& \textbf{Symbol}
& \textbf{Values and Description} \\

\midrule

\texttt{completion\_status}
& $\hat{c}_r$
& \textsc{complete} if all requirements appear satisfied,
  \textsc{incomplete} if work remains, or
  \textsc{unverifiable} if the available evidence is insufficient. \\

\texttt{decision}
& $d_r$
& \textsc{execute} to perform the remaining work,
  \textsc{verify} to obtain or confirm task information, or
  \textsc{fallback} to resume the task without Planner guidance. \\

\texttt{objective}
& $g_r$
& The remaining work and applicable edit preservation requirements,
  or the task information to obtain or confirm. \\

\texttt{completion\_conditions}
& $\mathcal{C}_r$
& A list of observable criteria for determining whether the
  current stage objective has been achieved. \\

\bottomrule
\end{tabularx}
\endgroup
\end{table}

When control returns to the agent, the Planner must determine which task requirements have been satisfied and what work remains. Let $G$ denote the original task specification, comprising the user's request and the applicable rules for preserving user edits. Although the GUI agent's execution history records its prior actions, the user may have completed additional steps or undone earlier work during the takeover. The current screen, meanwhile, may reveal only part of the task state. The Planner therefore needs to interpret the agent's execution history alongside newly available observations to reassess progress against $G$.

As illustrated in Step~1 of Fig.~\ref{fig:overall_framework}, the Host combines the GUI agent's prior actions, execution feedback, and relevant screenshots with the current observation. By relating past execution to the current device state, the Planner can reassess task progress and identify any additional information needed to guide recovery. We denote the execution evidence assembled for the $r$-th Planner invocation by $\mathcal{E}_r$. When additional verification is needed, the Host can incorporate the resulting observations and execution feedback into $\mathcal{E}_{r+1}$. Throughout this process, the evidence excludes all user actions and screenshots from the takeover period.

Given the original task specification $G$ and the execution evidence $\mathcal{E}_r$, the Recovery Planner $\mathcal{P}$ generates structured recovery guidance to support both branch selection and subsequent GUI execution (Step~2 in Fig.~\ref{fig:overall_framework}). The Planner estimates the current completion status of the original task and determines an appropriate recovery branch. It further specifies a stage objective and observable completion conditions, allowing the GUI agent to understand what to accomplish and how to assess whether the objective has been met. Formally, the recovery planning process is expressed as
\begin{equation}
    (\hat{c}_r, d_r, g_r, \mathcal{C}_r)
    \leftarrow \mathcal{P}(G, \mathcal{E}_r),
    \label{eq:recovery_planning}
\end{equation}
where $\hat{c}_r$, $d_r$, $g_r$, and $\mathcal{C}_r$ denote the estimated task completion status, the selected recovery branch, the stage objective, and the set of observable completion conditions at the $r$-th Planner invocation, respectively.
Table~\ref{tab:recovery_guidance} details the possible values and semantics of these fields, while Appendix~\ref{app:planner-prompt} provides the core instructions of the Planner prompt used to generate this guidance. 
The Host validates the resulting guidance and coordinates the corresponding recovery branch, as described in the following subsection.

\subsection{Recovery Branch Design}
\begin{figure}
    \centering
    \includegraphics[width=0.9\linewidth]{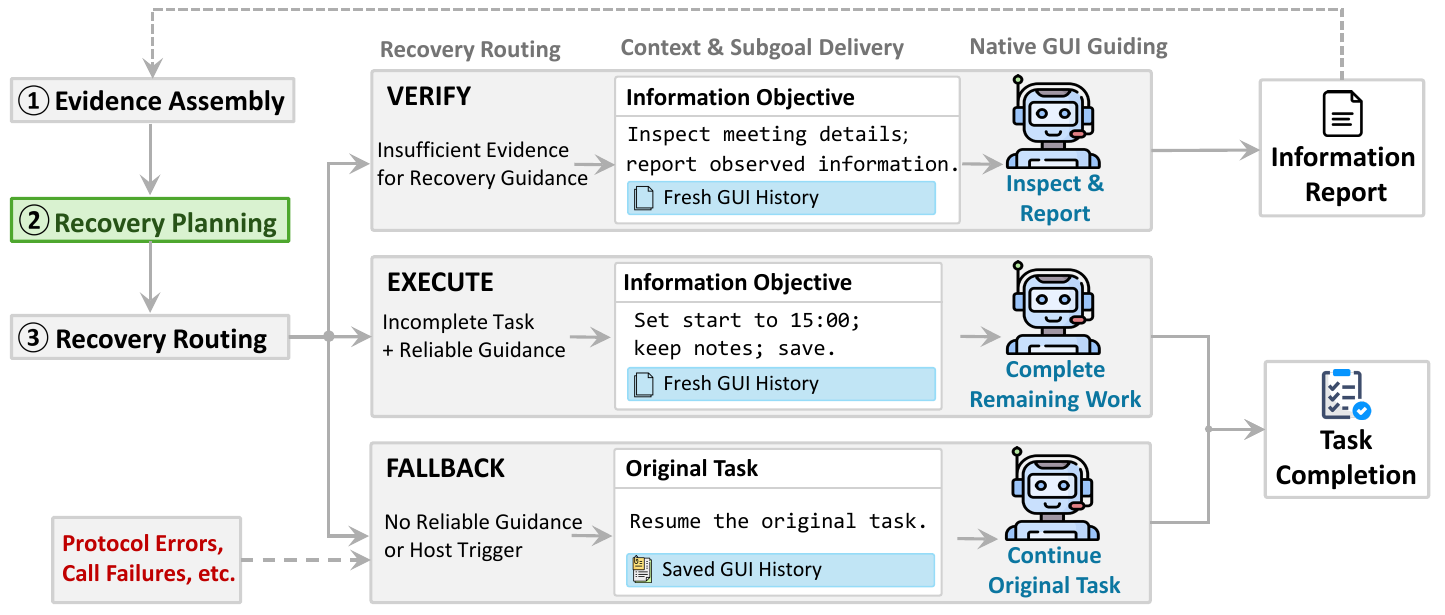}
    \caption{Adaptive recovery branches in HandoffHarness. When additional evidence is needed, \textsc{verify} directs the GUI Agent to inspect relevant information and report its observations to the Host for subsequent recovery planning. When the remaining work is clear, \textsc{execute} enables the GUI Agent to complete it while preserving permitted user edits. Both branches start with a fresh interaction history. If reliable recovery guidance is unavailable or runtime exceptions such as protocol errors or Planner call failures occur, the Host activates \textsc{fallback}, restoring the pre-takeover interaction history so that the GUI Agent can resume the original task from the current device state.}
    \label{fig:branchdesign}
\end{figure}

A user takeover may advance the original task, complete it entirely, or undo previous progress. Depending on the available evidence, the agent may be able to proceed directly or require additional information to determine what remains to be done. The system must also accommodate situations where recovery planning fails to provide reliable guidance. To address these varying recovery needs, HandoffHarness introduces three recovery branches, \textsc{execute}, \textsc{verify}, and \textsc{fallback}. At Step~3 of Fig.~\ref{fig:overall_framework}, the Host selects the appropriate branch based on the Planner's decision $d_r$ and runtime conditions, as detailed in Fig.~\ref{fig:branchdesign}. This adaptive strategy allows the agent to obtain additional evidence when needed while avoiding unnecessary GUI interactions and planning overhead when the remaining work is already clear.

\noindent\textbf{EXECUTE}. The Planner selects $d_r = \textsc{execute}$ when it estimates that the original task remains incomplete ($\hat{c}_r = \textsc{incomplete}$) and has sufficient evidence to determine the remaining work. The stage objective $g_r$ encompasses all remaining work and applicable preservation requirements, while $\mathcal{C}_r$ specifies the observable conditions for completion. In the calendar example, the objective is to set the meeting's start time to 15:00, retain any existing notes, and save the changes. The GUI agent can inspect the meeting details and perform the necessary updates autonomously through its native interaction protocol, without further calls to the Planner.

\noindent\textbf{VERIFY}. When the available evidence is insufficient to determine the remaining work, the Planner can select $d_r = \textsc{verify}$ to obtain additional information. In this case, $g_r$ specifies what the GUI agent should inspect, and $\mathcal{C}_r$ identifies the information it should report. For example, the Planner may instruct the GUI agent to inspect the meeting details and report the saved start time without modifying the event. The agent's completion signal marks only the end of this information-gathering stage. The Host then incorporates the resulting observations and execution feedback into $\mathcal{E}_{r+1}$, enabling the Planner to reassess task progress and determine how to proceed.

\noindent\textbf{FALLBACK}. To prevent failures in recovery planning from prematurely terminating the task, the Host can trigger \textsc{fallback} when a Planner call fails, or its output violates the recovery protocol. The Planner may also select $d_r = \textsc{fallback}$ when it cannot provide reliable guidance for either execution or verification. In both cases, the Host restores the GUI agent's pre-takeover interaction history while preserving the current device state. The GUI agent then resumes the original task $G$ through its native interaction protocol, without further dependence on the Planner.

Together, these three branches allow HandoffHarness to balance recovery correctness and execution efficiency while maintaining task execution when recovery planning fails. 
The selected branch determines which interaction history the GUI Agent should retain and what task-level guidance it should receive. 
In the following subsection, we describe how the Host accommodates these branch-specific requirements through context isolation and subgoal delivery.

\subsection{Context Isolation and Subgoal Delivery}
Once a recovery branch is selected, the Host prepares the GUI agent's execution context (Step~4 in Fig.~\ref{fig:overall_framework}). To mitigate the influence of outdated assumptions, the Host manages interaction history according to the current recovery stage. For \textsc{execute} and \textsc{verify}, it further supplements the original task specification with the Planner's stage objective and observable completion conditions.

\subsubsection{Interaction History Isolation} The Host maintains the execution evidence $\mathcal{E}_r$ used by the Planner separately from the GUI agent's interaction history $H^{\mathrm{GUI}}_{s,t}$, where $s$ denotes the recovery stage and $t$ indexes interactions within that stage. This separation allows the Planner to draw on prior execution records even when the GUI agent starts with a fresh interaction history. Let $H^{\mathrm{GUI}}_{\mathrm{pre}}$ denote the interaction history saved before the takeover. The Host initializes the history for each recovery stage as follows.
\begin{equation}
    H^{\mathrm{GUI}}_{s,0} =
    \begin{cases}
        \langle\rangle,
        & s \in \{\textsc{verify}, \textsc{execute}\}, \\[4pt]
        H^{\mathrm{GUI}}_{\mathrm{pre}},
        & s = \textsc{fallback}.
    \end{cases}
    \label{eq:history_initialization}
\end{equation}
Here, $\langle\rangle$ denotes an empty interaction history. The original task specification, current observation, and applicable stage guidance remain available to the GUI agent.

Within each stage, the GUI agent maintains its interaction history according to its native update rule,
\begin{equation}
    H^{\mathrm{GUI}}_{s,t+1}
    = \mathcal{U}^{\mathrm{native}}_{\mathrm{GUI}}
    \left(H^{\mathrm{GUI}}_{s,t}, \Delta h_t\right),
    \label{eq:history_update}
\end{equation}
where $\Delta h_t$ captures the observation, action, and execution feedback associated with interaction $t$. For a subsequent invocation in stage $s$, the Host retains the accumulated history if the stage remains unchanged and otherwise initializes the history according to the new stage:
\begin{equation}
    H^{\mathrm{GUI}}_{s',\mathrm{in}} =
    \begin{cases}
        H^{\mathrm{GUI}}_{s,t},
        & s' = s, \\[4pt]
        H^{\mathrm{GUI}}_{s',0},
        & s' \neq s.
    \end{cases}
    \label{eq:history_transition}
\end{equation}
For example, when transitioning from \textsc{verify} to \textsc{execute}, the Planner can use the verification results in $\mathcal{E}_{r+1}$ to refine the execution objective. The GUI agent then begins execution with the updated objective and a fresh interaction history, benefiting from the verification results without inheriting the preceding interactions.

\subsubsection{Subgoal Delivery and Native Execution.} To convey the Planner's assessment of task progress while retaining the original task requirements, the Host delivers the stage objective $g_r$ and its observable completion conditions $\mathcal{C}_r$ alongside the original task specification $G$ (Step~4 in Fig.~\ref{fig:overall_framework}). While $G$ provides the overall task context and preservation requirements, $g_r$ specifies the subgoal for the current stage. In \textsc{execute}, this subgoal encompasses all remaining work, whereas in \textsc{verify}, it specifies the information to gather or confirm. The completion conditions $\mathcal{C}_r$ further guide the agent in determining whether the subgoal has been achieved.

The GUI agent combines these inputs with the current observation $o_t$ and interaction history $H^{\mathrm{GUI}}_{s,t}$ to select its next action $a_t$ through its native execution policy $\pi^{\mathrm{native}}_{\mathrm{GUI}}$ (Step~5 in Fig.~\ref{fig:overall_framework}):
\begin{equation}
    a_t \leftarrow \pi^{\mathrm{native}}_{\mathrm{GUI}}
    \left(G, g_r, \mathcal{C}_r, o_t, H^{\mathrm{GUI}}_{s,t}\right),
    \quad s \in \{\textsc{verify}, \textsc{execute}\}.
    \label{eq:native_execution}
\end{equation}
This formulation captures the information available for action selection while accommodating each GUI agent's native message format and action protocol. In \textsc{fallback}, the agent relies on $G$, the current observation, and the restored interaction history without additional subgoal guidance. 
Appendix~\ref{app:gui-prompts} illustrates these differences through representative GUI agent prompts under No Recovery and the three recovery branches of HandoffHarness. 
Throughout execution, the GUI agent follows its native observe--decide--act loop, returning observations and execution feedback to the Host.

\section{Benchmark-Based Evaluation}
\label{evaluation}
We evaluate the effectiveness and execution cost of HandoffHarness on HandoffBench across 13 GUI agents and five types of user takeover.
We first introduce HandoffBench and its evaluation protocol, followed by the experimental setup, recovery baselines, and evaluation metrics.
We then conduct cross-model evaluations, ablation studies, and comparative experiments to address the following three research questions:

\noindent\textbf{RQ1:} How effective is HandoffHarness across different GUI agents and takeover types?

\noindent\textbf{RQ2:} How do individual mechanisms used in HandoffHarness affect recovery performance?

\noindent\textbf{RQ3:} How does the choice of Recovery Planner affect recovery performance?

\subsection{HandoffBench and Evaluation Protocol}
\begin{figure}
    \centering
    \includegraphics[width=0.9\linewidth]{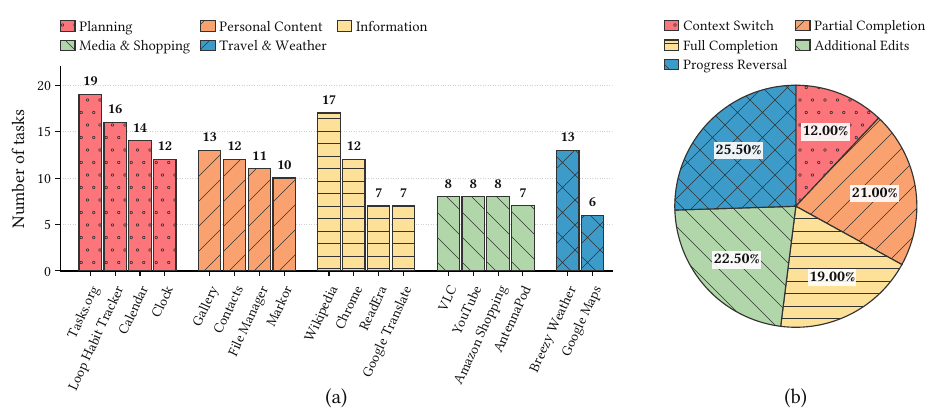}
    \caption{Distribution of the 200 task instances in HandoffBench. (a) Number of task instances across 18 mobile apps grouped into five categories. (b) Percentage distribution across five takeover types.}
    \label{fig:benchdata}
\end{figure}

We designed HandoffBench to evaluate whether mobile GUI agents can fulfill the original user request and preserve permitted user edits without observing the user's actions during a takeover. As shown in Fig.~\ref{fig:benchdata}(a), HandoffBench comprises 200 task instances across 18 mobile applications spanning five domains, including planning, personal content management, information access, media and shopping, and travel and weather. Each instance specifies an original task, an initial application state, a scripted takeover triggered by task progress, and independent criteria for evaluating the final outcome.

We distinguish five types of user takeover based on their effects on the execution context and task state. A \emph{Context Switch} changes the active application or screen without necessarily altering task progress. Three other types capture changes in the amount of work remaining. In \emph{Partial Completion}, the user completes part of the remaining work, whereas in \emph{Full Completion}, the user fulfills all outstanding requirements, leaving the agent to recognize that no further modifications are needed. Conversely, \emph{Progress Reversal} occurs when the user undoes previously completed work. Finally, \emph{Additional Edits} introduce changes beyond the original request that the agent must preserve during subsequent execution. Fig.~\ref{fig:benchdata}(b) presents the distribution of task instances by their takeover type. Appendix~\ref{app:handoffbench-examples} provides a representative task example for each type, detailing the takeover trigger, user intervention, state at handoff, and success criteria.

\begin{figure}
    \centering
    \includegraphics[width=1\linewidth]{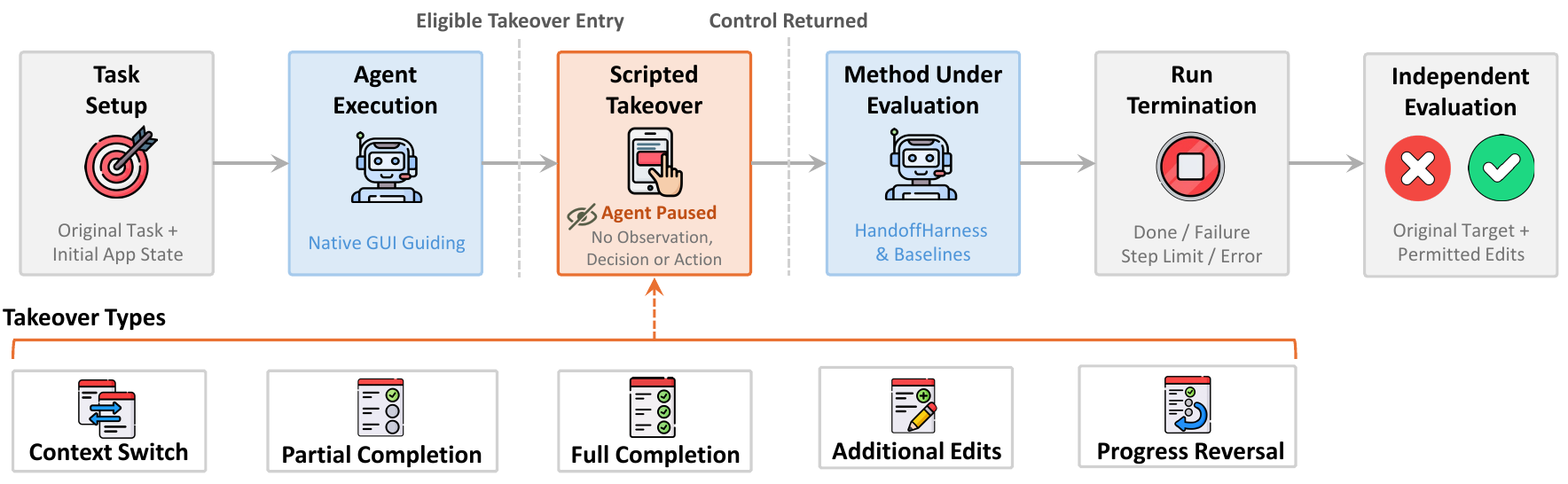}
    \caption{Overview of HandoffBench and its evaluation protocol. When the GUI Agent reaches a predefined takeover point, HandoffBench pauses its execution and simulates one of the five takeover types through scripted actions. Upon regaining control, the agent resumes execution using HandoffHarness or a baseline method, without access to the intervening actions or screen contents. An independent evaluator then verifies whether the final state satisfies the original task requirements and preserves permitted user edits.}
    \label{fig:benchprotocol}
\end{figure}

As illustrated in Fig.~\ref{fig:benchprotocol}, each run in HandoffBench begins with the GUI agent executing the original task from the specified initial state using its native interaction protocol. HandoffBench triggers a takeover when a predefined, task-specific progress condition is met. However, execution trajectories can vary even across runs of the different agents on the same task. GUI agent may complete the task without passing through the designated takeover point or fail to reach it before execution terminates. Accordingly, only runs in which a takeover occurs are eligible for recovery evaluation. Once the trigger condition is met, HandoffBench suspends the agent and executes a predefined script that simulates the user's actions. During this interval, the agent can neither observe nor control the device. Upon regaining control, the agent receives a fresh GUI observation and resumes the original task under the recovery method being evaluated. 

A run terminates when the agent reports completion or failure, exhausts its decision budget, or encounters a terminal error. HandoffBench independently evaluates the final application state against the original task requirements and the preservation rules. Recovery succeeds only if the original request is fulfilled and all applicable user edits are preserved. In the calendar example illustrated in Fig.~\ref{fig:example}, retaining the user's note while leaving the meeting scheduled for 14:00 violates the original request. Rescheduling the meeting to 15:00 while discarding the note violates the preservation requirement. Both outcomes constitute recovery failures.

\subsection{Experimental Setup and Metrics}
\noindent\textbf{Models and Execution Settings.} We evaluate HandoffHarness on HandoffBench with 13 GUI agents, comprising four commercial models and nine specialized GUI models ranging from 2B to 9B parameters as shown in Table~\ref{tab:overall_perform}. Each GUI agent retains its native protocol for GUI interaction and task termination. Unless otherwise specified, HandoffHarness uses Qwen3.8-MAX~\cite{QwenTeam2026Qwen38Max} as the Recovery Planner. Across all methods, each run has a budget of 30 GUI decisions shared between execution before and after takeover. This budget includes GUI decisions made during verification and final completion checks, while scripted user actions consume no decision budget.

\noindent\textbf{Recovery Baselines.} We compare HandoffHarness with three baselines to examine the roles of explicit handoff notifications and interaction history in task recovery.
\begin{itemize}
    \item \textbf{No Recovery.} The GUI agent retains its pre-takeover interaction history and directly resumes the original task without any explicit notification that control has been returned.

    \item \textbf{Return Notice.} The GUI agent retains its pre-takeover interaction history and receives a one-time notification informing it that control has been returned and instructing it to continue the original task.

    \item \textbf{Reset Context.} The agent's pre-takeover interaction history is cleared before its first post-handoff decision. The agent receives the same notification as in Return Notice and accumulates a new interaction history as execution proceeds.
\end{itemize}

Under all three baselines, the GUI agent retains the original task specification and preservation rules, receives a fresh GUI observation upon regaining control, and continues execution without a Recovery Planner or externally generated subgoals.

\noindent\textbf{Evaluation Metrics.} We evaluate task performance and recovery cost using five metrics. Task success is independently assessed based on whether the final state satisfies the original task requirements and preserves permitted user edits.

\begin{itemize}
    \item \textbf{Success Rate (SR).} SR measures the percentage of successful runs under a given experimental condition. 
    We use SR to assess the impact of user takeover on overall task performance and to evaluate end-to-end task execution on physical devices.

    \item \textbf{Recovery Rate (RR).} RR measures the percentage of successful recoveries after control returns to the GUI agent. We use RR as the primary metric for evaluating recovery performance on HandoffBench. Appendix~\ref{app:evaluation-coverage} details the sample selection and matching procedures and reports the sample sizes for each GUI agent across experiments.
\end{itemize}

We quantify recovery cost in terms of GUI decisions and Planner resource consumption. All three cost metrics include both successful and failed recovery runs.

\begin{itemize}
    \item \textbf{GUI Decisions (GD).} GD measures the average number of GUI decisions per run after control returns to the agent, including those for verification. We use GD to assess the execution efficiency of the GUI agent during recovery.

    \item \textbf{Planner Calls.} We measure the average number of Planner requests per run during recovery preparation, including failed requests. This metric reflects how frequently each recovery strategy relies on the Recovery Planner.

    \item \textbf{Planner Token Usage.} We sum the input and output tokens across all Planner calls within each run and average these totals over runs with complete token usage records. This metric represents the inference cost of recovery planning.
\end{itemize}

\subsection{Overall Performance Evaluation (RQ1)}
\subsubsection{Recovery Method Comparison}
\begin{table}[t]
\centering
\caption{Comparison of four recovery methods across 13 GUI agents on HandoffBench. Boldface indicates the highest RR in each row. Bracketed values and arrows indicate absolute changes and the direction of changes, respectively, relative to No Recovery. The last row reports the averages values across all models.}
\label{tab:overall_perform}
\begingroup
\fontsize{8.8}{10.8}\selectfont
\setlength{\tabcolsep}{1.8pt}
\renewcommand{\arraystretch}{1.12}

\begin{tabular*}{\linewidth}{@{\extracolsep{\fill}}lcccccccc@{}}
\toprule
\multirow{2}{*}{\textbf{GUI agent}}
& \multicolumn{2}{c}{\textbf{No Recovery}}
& \multicolumn{2}{c}{\textbf{Return Notice}}
& \multicolumn{2}{c}{\textbf{Reset Context}}
& \multicolumn{2}{c}{\textbf{HandoffHarness}} \\
\cmidrule(lr){2-3}\cmidrule(lr){4-5}
\cmidrule(lr){6-7}\cmidrule(lr){8-9}
& \textbf{RR (\%)} & \textbf{GD}
& \textbf{RR (\%)} & \textbf{GD}
& \textbf{RR (\%)} & \textbf{GD}
& \textbf{RR (\%)} & \textbf{GD} \\
\midrule

\multicolumn{9}{@{}l}{\HHGroup{Commercial general-purpose models}} \\
\addlinespace[1pt]

Qwen3.8-Flash~\cite{QwenTeam2026Qwen38FlashNext} & 58.72 & 6.32
& \HHDelta{58.72}{0.00}{HHNeutral} & \HHDirection{6.36}{\uparrow}
& \HHDelta{71.56}{+12.84}{HHUp} & \HHDirection{7.28}{\uparrow}
& \HHDelta{\textbf{77.06}}{+18.35}{HHUp} & \HHDirection{7.38}{\uparrow} \\

GPT-5.6 Luna~\cite{OpenAI2026GPT56} & 82.44 & 6.86
& \HHDelta{90.84}{+8.40}{HHUp} & \HHDirection{6.02}{\downarrow}
& \HHDelta{\textbf{93.13}}{+10.69}{HHUp} & \HHDirection{6.51}{\downarrow}
& \HHDelta{85.50}{+3.05}{HHUp} & \HHDirection{9.14}{\uparrow} \\

Claude Opus 5~\cite{Anthropic2026ClaudeOpus5} & 59.00 & 8.57
& \HHDelta{59.00}{0.00}{HHNeutral} & \HHDirection{7.86}{\downarrow}
& \HHDelta{\textbf{70.00}}{+11.00}{HHUp} & \HHDirection{8.38}{\downarrow}
& \HHDelta{67.00}{+8.00}{HHUp} & \HHDirection{11.33}{\uparrow} \\

DeepSeek-V4.1-Flash~\cite{DeepSeekAI2026DeepSeekV41Flash} & 57.28 & 9.13
& \HHDelta{61.17}{+3.88}{HHUp} & \HHDirection{10.10}{\uparrow}
& \HHDelta{58.25}{+0.97}{HHUp} & \HHDirection{9.53}{\uparrow}
& \HHDelta{\textbf{66.02}}{+8.74}{HHUp} & \HHDirection{9.17}{\uparrow} \\

\midrule
\addlinespace[2pt]
\multicolumn{9}{@{}l}{\HHGroup{Open-source GUI-specialized models}} \\
\addlinespace[1pt]

GUI-Owl-1.5-2B~\cite{Xu2026MobileAgentV35} & 38.10 & 8.75
& \HHDelta{30.48}{-7.62}{HHDown} & \HHDirection{10.83}{\uparrow}
& \HHDelta{35.24}{-2.86}{HHDown} & \HHDirection{12.80}{\uparrow}
& \HHDelta{\textbf{52.38}}{+14.29}{HHUp} & \HHDirection{9.33}{\uparrow} \\

UI-Venus-1.5-2B~\cite{VenusTeam2026UIVenus15} & 33.33 & 12.02
& \HHDelta{38.38}{+5.05}{HHUp} & \HHDirection{12.76}{\uparrow}
& \HHDelta{40.40}{+7.07}{HHUp} & \HHDirection{12.74}{\uparrow}
& \HHDelta{\textbf{54.55}}{+21.21}{HHUp} & \HHDirection{11.24}{\downarrow} \\

MAI-UI-2B~\cite{Zhou2025MAIUI} & 38.71 & 15.26
& \HHDelta{30.11}{-8.60}{HHDown} & \HHDirection{16.54}{\uparrow}
& \HHDelta{20.43}{-18.28}{HHDown} & \HHDirection{17.20}{\uparrow}
& \HHDelta{\textbf{46.24}}{+7.53}{HHUp} & \HHDirection{13.98}{\downarrow} \\

PhoneBuddy-4B~\cite{Tang2026PhoneBuddy} & 67.33 & 9.80
& \HHDelta{71.29}{+3.96}{HHUp} & \HHDirection{9.46}{\downarrow}
& \HHDelta{69.31}{+1.98}{HHUp} & \HHDirection{10.79}{\uparrow}
& \HHDelta{\textbf{79.21}}{+11.88}{HHUp} & \HHDirection{7.61}{\downarrow} \\

GUI-Owl-1.5-4B~\cite{Xu2026MobileAgentV35} & 57.89 & 8.89
& \HHDelta{50.88}{-7.02}{HHDown} & \HHDirection{8.84}{\downarrow}
& \HHDelta{56.14}{-1.75}{HHDown} & \HHDirection{9.86}{\uparrow}
& \HHDelta{\textbf{66.67}}{+8.77}{HHUp} & \HHDirection{8.35}{\downarrow} \\

Holo-3.1-4B~\cite{HCompany2026Holo31} & 56.12 & 12.03
& \HHDelta{60.20}{+4.08}{HHUp} & \HHDirection{12.32}{\uparrow}
& \HHDelta{60.20}{+4.08}{HHUp} & \HHDirection{13.44}{\uparrow}
& \HHDelta{\textbf{73.47}}{+17.35}{HHUp} & \HHDirection{10.66}{\downarrow} \\

GUI-Owl-1.5-8B~\cite{Xu2026MobileAgentV35} & 54.78 & 12.20
& \HHDelta{48.70}{-6.09}{HHDown} & \HHDirection{12.50}{\uparrow}
& \HHDelta{50.43}{-4.35}{HHDown} & \HHDirection{13.89}{\uparrow}
& \HHDelta{\textbf{60.00}}{+5.22}{HHUp} & \HHDirection{13.25}{\uparrow} \\

OpenMobile-2-9B~\cite{Yan2026OpenMobile2} & 71.96 & 5.36
& \HHDelta{71.96}{0.00}{HHNeutral} & \HHDirection{5.75}{\uparrow}
& \HHDelta{80.37}{+8.41}{HHUp} & \HHDirection{8.04}{\uparrow}
& \HHDelta{\textbf{85.98}}{+14.02}{HHUp} & \HHDirection{6.34}{\uparrow} \\

MAI-Gym-9B~\cite{Tong2026MAIGym} & 61.48 & 11.88
& \HHDelta{54.10}{-7.38}{HHDown} & \HHDirection{12.34}{\uparrow}
& \HHDelta{54.92}{-6.56}{HHDown} & \HHDirection{12.95}{\uparrow}
& \HHDelta{\textbf{65.57}}{+4.10}{HHUp} & \HHDirection{12.05}{\uparrow} \\

\midrule
\addlinespace[1pt]

\textit{All-model average} & 57.48 & 9.68
& \HHDelta{56.62}{-0.86}{HHDown} & \HHDelta{10.00}{+0.32}{HHNeutral}
& \HHDelta{59.41}{+1.93}{HHUp} & \HHDelta{10.91}{+1.23}{HHNeutral}
& \HHDelta{\textbf{68.15}}{+10.67}{HHUp} & \HHDelta{9.96}{+0.28}{HHNeutral} \\

\bottomrule
\end{tabular*}
\endgroup
\end{table}

Table~\ref{tab:overall_perform} compares the RR and average GD of HandoffHarness and the three baselines across 13 GUI agents. HandoffHarness achieves the highest overall RR of 68.15\%, an absolute improvement of 10.67\% over No Recovery (57.48\%). Return Notice yields a slightly lower RR of 56.62\%, while Reset Context improves RR to 59.41\%. HandoffHarness further outperforms this strongest baseline by 8.73\%. These results suggest that notifying agents of the handoff or discarding potentially outdated interaction history alone provides limited support for reassessing task progress.

HandoffHarness improves RR over No Recovery for all 13 GUI agents and achieves the highest RR among the four methods for 11 agents, including all nine specialized GUI models. The largest absolute gains are observed on UI-Venus-1.5-2B (21.21\%), Qwen3.8-Flash (18.35\%), and Holo-3.1-4B (17.35\%). Notably, for five of the nine specialized GUI models, both Return Notice and Reset Context yield lower RR than No Recovery. For example, on MAI-UI-2B, RR drops from 38.71\% with No Recovery to 30.11\% with Return Notice and 20.43\% with Reset Context, whereas HandoffHarness increases RR to 46.24\%. Both baselines still require the GUI agent to independently infer task progress and determine the remaining work. The consistent gains across specialized GUI models suggest that these agents may particularly benefit from explicit task-level recovery guidance. For GPT-5.6-luna and Claude Opus 5, however, Reset Context achieves higher RR than HandoffHarness, suggesting that some commercial models may be capable of inferring the remaining work from the original task and current observation once potentially misleading interaction history is removed.

In terms of GUI execution cost, HandoffHarness achieves an aggregate GD of 9.96, only 0.28 more than No Recovery (9.68) and 0.95 fewer than Reset Context (10.91). Across all nine specialized GUI models, HandoffHarness achieves both higher RR and fewer GD than Reset Context. This suggests that explicit recovery guidance can help agents complete the remaining work with fewer GUI interactions. The varying effectiveness of Reset Context across models further motivates examining how recovery performance depends on the type of user takeover.

\subsubsection{Performance across Takeover Types}
\begin{figure}[t]
    \centering
    \includegraphics[width=0.75\linewidth]{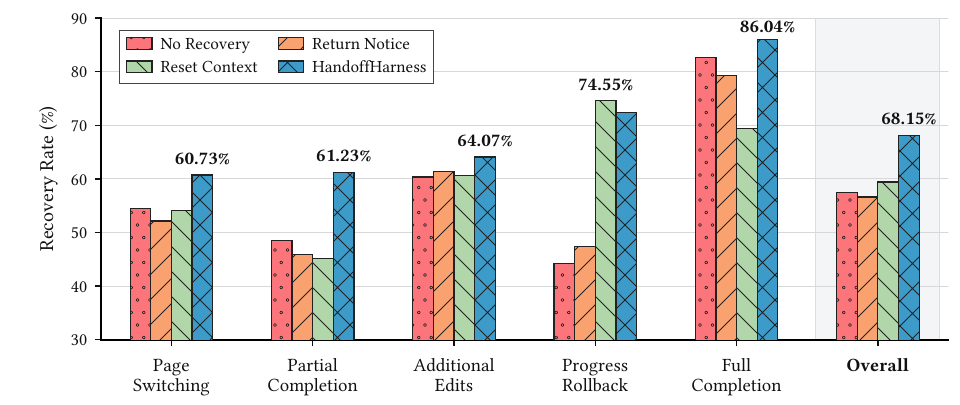}
    \caption{RR of four recovery methods across five user takeover types, aggregated over all tested GUI agents. The values above the bars indicate the highest RR for each takeover type and overall.}
    \label{fig:takeovertype}
\end{figure}

Fig.~\ref{fig:takeovertype} compares the RRs of the four methods across five takeover types, aggregating the matched runs from Table~\ref{tab:overall_perform} across all 13 GUI agents. HandoffHarness outperforms No Recovery across all five types and achieves the highest RR in four. The largest gains occur in Progress Reversal and Partial Completion, where HandoffHarness improves RR from 44.20\% to 72.32\% and from 48.46\% to 61.23\%, respectively. More modest gains are observed in Context Switch and Additional Edits. Progress Reversal is the only scenario in which Reset Context outperforms HandoffHarness, achieving an RR of 74.55\%.

The two largest gains correspond to changes in task progress in opposite directions. In Progress Reversal, the agent must revisit previously completed work that the user has undone. In Partial Completion, it must recognize the user's contributions and avoid repeating completed work. HandoffHarness addresses both situations by combining pre-takeover execution evidence with the current observation to reassess task progress and formulate objectives for the remaining work. Full Completion presents a different challenge, requiring the agent to recognize that no further modifications are necessary. Here, HandoffHarness achieves an RR of 86.04\%, compared with 82.64\% for No Recovery and 69.43\% for Reset Context. These findings highlight the value of adapting recovery guidance to the task state at handoff, including whether any work remains at all.

\subsection{Ablation and Comparative Studies (RQ2/RQ3)}
\subsubsection{Context Isolation and Subgoal Delivery}
\begin{figure}[t]
    \centering
    \includegraphics[width=1\linewidth]{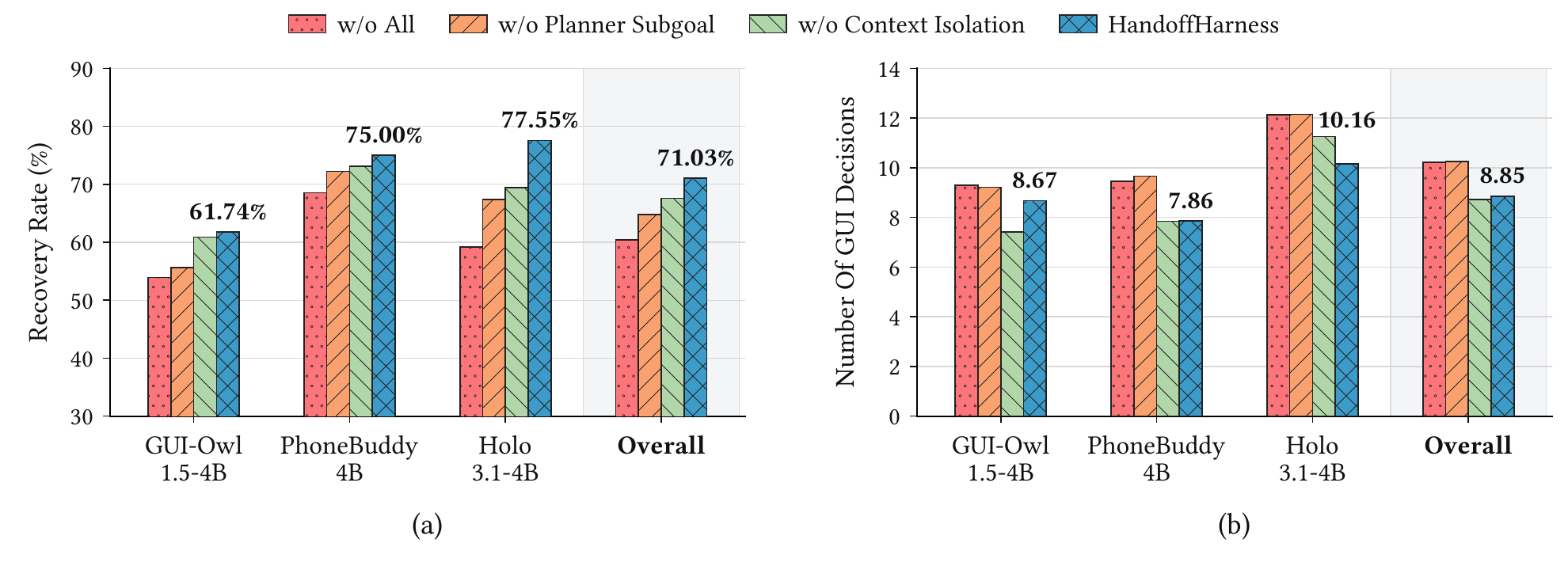}
    \caption{Ablation study of context isolation and subgoal delivery in HandoffHarness. The values above the bars indicate the RR in (a) and GD in (b) achieved by the full HandoffHarness configuration for each GUI agent and overall.}
    \label{fig:ablation}
\end{figure}

To assess the contributions of context isolation and subgoal delivery, we conduct an ablation study on three specialized GUI models, namely GUI-Owl-1.5-4B, PhoneBuddy-4B, and Holo-3.1-4B. We compare four configurations: (1) \textit{w/o All}, which disables both components, (2) \textit{w/o Planner Subgoal}, which retains context isolation but omits Planner-generated subgoals, (3) \textit{w/o Context Isolation}, which retains the pre-takeover interaction history while providing Planner-generated subgoals, and (4) \textit{HandoffHarness}, which incorporates both components. Fig.~\ref{fig:ablation}(a) and (b) present the corresponding RR and GD, respectively.

Both context isolation and subgoal delivery improve recovery performance individually, increasing the aggregate RR from 60.44\% with \textit{w/o All} to 64.80\% and 67.60\%, respectively. Combining both components yields the highest RR across all three GUI models, with HandoffHarness achieving an aggregate RR of 71.03\%, outperforming context isolation alone by 6.23\% and subgoal delivery alone by 3.43\%. This advantage is particularly pronounced on Holo-3.1-4B, where combining both components increases RR to 77.55\%, compared with 67.35\% and 69.39\% for the respective single-component configurations. Meanwhile, HandoffHarness reduces aggregate GD from 10.21 to 8.85, remaining close to the lowest GD of 8.73 achieved with subgoal delivery alone. These results highlight the complementary roles of the two components. Context isolation mitigates interference from potentially outdated execution history, while subgoal delivery directs the agent toward unmet task requirements. Together, they enable more reliable recovery while maintaining a low GD cost.

\subsubsection{Recovery Branch Strategies}
\begin{figure}[t]
    \centering
    \includegraphics[width=1\linewidth]{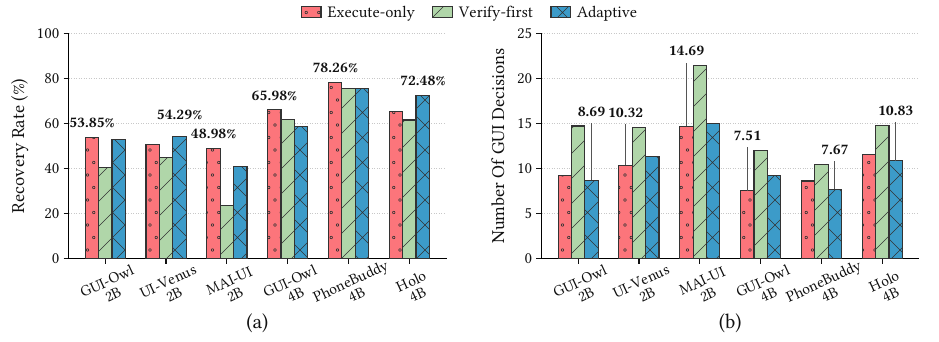}
    \caption{Comparison of three recovery branch strategies across six GUI agents in terms of (a) RR and (b) GD. The values above the bars indicate the highest RR and the lowest GD for each GUI agent, respectively.}
    \label{fig:branch}
\end{figure}

\begin{table}[t]
\centering
\caption{Comparison of three recovery branch strategies across six GUI agents in terms of Planner Calls and Planner Token Usage. Both metrics are averaged over tasks with complete usage records across all three strategies.}
\label{tab:branch_planner_costs}
\begingroup
\fontsize{9.2}{11.4}\selectfont
\setlength{\tabcolsep}{3.4pt}
\renewcommand{\arraystretch}{1.07}

\begin{tabular}{
  @{}l
  !{\hspace{2pt}}
  cc
  !{\hspace{3pt}}
  cc
  !{\hspace{3pt}}
  cc@{}
}
\toprule

\multirow{2}{*}[-7.8pt]{\textbf{GUI agent}}
& \multicolumn{2}{c}{\textbf{Execute-only}}
& \multicolumn{2}{c}{\textbf{Verify-first}}
& \multicolumn{2}{c}{\textbf{Adaptive}} \\

\cmidrule(lr){2-3}
\cmidrule(lr){4-5}
\cmidrule(l){6-7}

& \textbf{Calls/task}
& \makecell[c]{\textbf{Tokens/task}\\\textbf{(k)}}
& \textbf{Calls/task}
& \makecell[c]{\textbf{Tokens/task}\\\textbf{(k)}}
& \textbf{Calls/task}
& \makecell[c]{\textbf{Tokens/task}\\\textbf{(k)}} \\
\midrule

GUI-Owl-1.5-2B
& \textbf{1.00} & \textbf{6.84}
& 1.84 & 18.94
& 1.11 & 8.47 \\

UI-Venus-1.5-2B
& \textbf{1.00} & \textbf{6.78}
& 1.69 & 15.13
& 1.08 & 7.89 \\

MAI-UI-2B
& \textbf{1.00} & \textbf{6.79}
& 1.40 & 11.61
& 1.03 & 7.24 \\

\addlinespace[2pt]

GUI-Owl-1.5-4B
& \textbf{1.00} & \textbf{6.83}
& 1.94 & 19.16
& 1.09 & 8.15 \\

PhoneBuddy-4B
& \textbf{1.00} & \textbf{6.80}
& 1.89 & 18.66
& 1.10 & 8.26 \\

Holo-3.1-4B
& \textbf{1.00} & \textbf{6.83}
& 1.78 & 16.57
& 1.12 & 8.63 \\

\bottomrule
\end{tabular}
\endgroup
\end{table}

To examine how the choice of recovery branch affects recovery performance and execution cost, we compare three strategies across three 2B and three 4B specialized GUI models using the same Recovery Planner. (1) \textit{Execute-only} directly enters \textsc{execute} with a Planner-generated subgoal. (2) \textit{Verify-first} initiates a verification stage to gather additional evidence before requesting an execution subgoal. (3) \textit{Adaptive}, the default strategy in HandoffHarness, selects among \textsc{execute}, \textsc{verify}, and \textsc{fallback} based on the available evidence and task state. Fig.~\ref{fig:branch}(a) and (b) report RR and GD, respectively, while Table~\ref{tab:branch_planner_costs} summarizes Planner calls and token consumption per task.

Verify-first yields lower RR and higher GD than Execute-only across all six models. The performance degradation is particularly pronounced on MAI-UI-2B, where RR drops from 48.98\% to 23.47\% and GD increases from 14.69 to 21.39. 
Verification consumes part of the shared GUI decision budget, potentially leaving the agent with too few decisions to complete the remaining work. 
Indeed, in 22\% of Verify-first runs, the agent exhausts its decision budget during verification before reaching \textsc{execute}. Adaptive reduces GD relative to Verify-first across all six models and achieves the highest RR on UI-Venus-1.5-2B and Holo-3.1-4B. On Holo-3.1-4B, Adaptive improves RR from 65.14\% to 72.48\% over Execute-only while reducing GD from 11.57 to 10.83. Execute-only achieves the highest RR on the remaining four models, indicating that the benefits of selective verification vary across GUI agents.

As shown in Table~\ref{tab:branch_planner_costs}, Adaptive also requires fewer Planner calls and tokens than Verify-first across all six models, averaging 1.03--1.12 calls per task, close to the single call required by Execute-only. On UI-Venus-1.5-2B, Adaptive reduces Planner calls from 1.69 to 1.08 and token consumption from 15.13k to 7.89k relative to Verify-first, while improving RR from 44.76\% to 54.29\% and reducing GD from 14.57 to 11.29. Compared with Execute-only, Adaptive achieves an additional 3.81\% improvement in RR at the cost of 0.08 additional Planner calls and 1.11k additional tokens per task. These results suggest that the Recovery Planner can help balance recovery effectiveness and execution cost by selecting an appropriate recovery branch based on whether the available evidence is sufficient to formulate a reliable execution objective.

\subsubsection{Planner Choice Selection}
\begin{table}[t]
\centering
\caption{RR and GD of three GUI agents with seven different models serving as the Recovery Planner. Bracketed values indicate changes relative to No Recovery. For each GUI agent, boldface highlights the highest individual RR and the higher category-level average RR.}
\label{tab:plannerchoice}
\begingroup
\fontsize{9.2}{11.4}\selectfont
\setlength{\tabcolsep}{3.4pt}
\renewcommand{\arraystretch}{1.07}

\renewcommand{\RPValue}[1]{#1}
\renewcommand{\RPHead}[1]{\textbf{#1}}
\renewcommand{\RPChange}[3]{%
  \mbox{#1\kern1.2pt{\fontsize{7.6}{8.6}\selectfont
  \textcolor{#3}{[\ensuremath{#2}]}}}%
}

\begin{tabular}{
  @{}l
  !{\hspace{2pt}}
  cc
  !{\hspace{3pt}}
  cc
  !{\hspace{3pt}}
  cc@{}
}
\toprule

\multirow{2}{*}{\textbf{Recovery Planner}}
& \multicolumn{2}{c}{\textbf{GUI-Owl-1.5-4B}}
& \multicolumn{2}{c}{\textbf{PhoneBuddy-4B}}
& \multicolumn{2}{c}{\textbf{Holo-3.1-4B}} \\

\cmidrule(lr){2-3}
\cmidrule(lr){4-5}
\cmidrule(l){6-7}

& \RPHead{RR (\%)} & \RPHead{GD}
& \RPHead{RR (\%)} & \RPHead{GD}
& \RPHead{RR (\%)} & \RPHead{GD} \\
\midrule

No Recovery
& \RPValue{52.17} & \RPValue{8.96}
& \RPValue{67.20} & \RPValue{9.23}
& \RPValue{60.58} & \RPValue{11.15} \\

\midrule
\multicolumn{7}{@{}l}{
  \RPGroup{Open-source GUI-specialized models}} \\
\addlinespace[1pt]

GUI-Owl-1.5-4B
& \RPValue{48.09} & \RPValue{8.25}
& \RPValue{60.90} & \RPValue{8.55}
& \RPValue{54.07} & \RPValue{12.89} \\

PhoneBuddy-4B
& \RPValue{57.35} & \RPValue{9.10}
& \RPValue{69.70} & \RPValue{8.78}
& \RPValue{67.19} & \RPValue{10.57} \\

Holo-3.1-4B
& \RPValue{48.89} & \RPValue{7.58}
& \RPValue{65.12} & \RPValue{7.80}
& \RPValue{62.76} & \RPValue{9.86} \\

\cmidrule{1-7}

\textit{Average}
& \RPChange{51.44}{-0.73}{RPDown}
& \RPChange{8.31}{-0.65}{RPNeutral}
& \RPChange{65.24}{-1.96}{RPDown}
& \RPChange{8.38}{-0.86}{RPNeutral}
& \RPChange{61.34}{+0.76}{RPUp}
& \RPChange{11.10}{-0.04}{RPNeutral} \\

\midrule
\multicolumn{7}{@{}l}{
  \RPGroup{Commercial general-purpose models}} \\
\addlinespace[1pt]

Qwen 3.8 MAX
& \RPValue{60.00} & \RPValue{8.76}
& \RPValue{76.74} & \RPValue{7.72}
& \RPValue{71.11} & \RPValue{10.24} \\

Qwen 3.8 Flash
& \RPValue{60.71} & \RPValue{8.12}
& \RPValue{\RPBest{78.36}} & \RPValue{7.46}
& \RPValue{\RPBest{73.72}} & \RPValue{10.85} \\

GPT-5.6-luna
& \RPValue{62.77} & \RPValue{9.43}
& \RPValue{70.29} & \RPValue{9.64}
& \RPValue{70.59} & \RPValue{11.39} \\

Claude-opus-5
& \RPValue{\RPBest{65.47}} & \RPValue{8.15}
& \RPValue{75.76} & \RPValue{8.27}
& \RPValue{70.80} & \RPValue{11.72} \\

\cmidrule{1-7}

\textit{Average}
& \RPChange{\RPBest{62.24}}{+10.06}{RPUp}
& \RPChange{8.62}{-0.34}{RPNeutral}
& \RPChange{\RPBest{75.29}}{+8.09}{RPUp}
& \RPChange{8.27}{-0.96}{RPNeutral}
& \RPChange{\RPBest{71.56}}{+10.97}{RPUp}
& \RPChange{11.05}{-0.10}{RPNeutral} \\

\bottomrule
\end{tabular}
\endgroup
\end{table}

To examine the suitability of different models for recovery planning, we pair each of the three 4B GUI agents used in our ablation study with seven candidate models for the Recovery Planner, including the same three GUI-specialized models and four commercial general-purpose models. 
Table~\ref{tab:plannerchoice} reports RR and GD for each configuration, together with the corresponding averages within each model category. 
Across all three GUI agents, every commercial model achieves a higher RR than both the No Recovery baseline and any of the specialized models. 
The commercial models achieve average RRs of 62.24\%, 75.29\%, and 71.56\% on GUI-Owl-1.5-4B, PhoneBuddy-4B, and Holo-3.1-4B, respectively, compared with 51.44\%, 65.24\%, and 61.34\% for the specialized models. 
Notably, using specialized models as the Recovery Planner can even lead to lower RR than No Recovery in some configurations.

These results suggest that proficiency in GUI interaction alone does not guarantee effective recovery planning. The Recovery Planner must integrate the original task requirements, pre-takeover execution history, and current observations to infer task progress and formulate objectives for the remaining work. Such requirements may favor the broader reasoning capabilities of commercial general-purpose models. 
Prior work on mobile GUI agents has demonstrated the benefits of selectively invoking cloud models during task execution~\cite{Zhou2025MAIUI,Jiang2026OpenPhone} and combining cloud-based planning with on-device execution~\cite{Yi2026EcoAgent}.
Given the superior recovery performance of commercial models as the Recovery Planner and the low Planner invocation frequency of the Adaptive strategy (1.03--1.12 calls per run), we recommend a device--cloud collaborative deployment of HandoffHarness.
Specifically, a cloud-based general-purpose model handles recovery planning, while a lightweight on-device GUI agent autonomously selects and executes individual actions.
This configuration confines cloud inference to recovery preparation, avoiding the need for a cloud request at every GUI decision.

\section{Physical-Device Evaluation}
To assess the practical effectiveness of HandoffHarness beyond HandoffBench, we evaluate our Android prototype on four smartphones with different hardware and system configurations.
We first introduce the prototype and evaluate its recovery performance, latency, and resource consumption.
We then report the findings of a two-phase user study involving 10 participants to investigate user experiences and takeover needs in everyday smartphone use.
Our evaluation addresses the following two research questions:

\noindent\textbf{RQ4:} How effective is HandoffHarness on physical devices, and what overhead does it incur?

\noindent\textbf{RQ5:} How do users perceive task recovery and the need for user takeover?

\subsection{Android Prototype}
To assess the feasibility of deploying HandoffHarness on physical devices, we implemented an Android prototype that supports user takeover and task recovery during autonomous GUI execution. The prototype handles screen observation, GUI action execution, and control handoffs on the device, while both the GUI agent and the Recovery Planner access remote inference services.

\begin{figure}[t]
    \centering
    \includegraphics[width=1\linewidth]{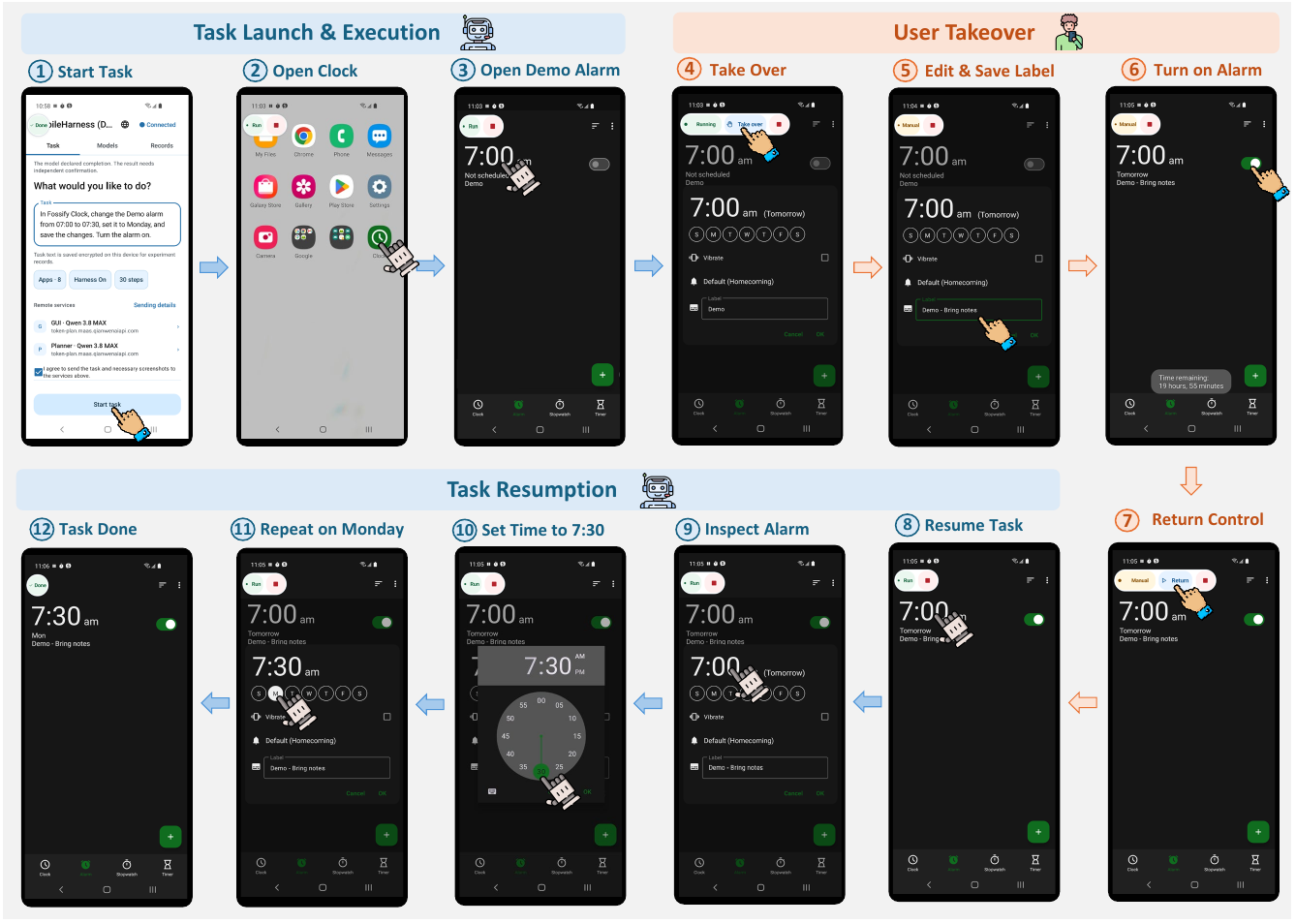}
    \caption{User takeover and task recovery with the HandoffHarness Android prototype. In Fossify Clock, the GUI agent completes the alarm configuration while preserving the user's changes to the alarm label and activation state.}
    \label{fig:phonedisplay}
\end{figure}

Fig.~\ref{fig:phonedisplay} illustrates the operation of the prototype through an alarm configuration task in Fossify Clock. On the task configuration screen (Step~1), users can enable or disable HandoffHarness, specify which applications the GUI agent is permitted to control, independently select models for the GUI agent and Recovery Planner, and set the execution step budget. Users then enter a natural language instruction and tap \textit{Start task} to initiate execution. During execution, a floating overlay displays the current execution status (e.g., \textit{Running}, \textit{Manual}, or \textit{Done}) and provides controls for managing device access across applications. As the agent opens Fossify Clock and navigates to the target alarm (Steps~2--3), the user can tap \textit{Take over} on the overlay to suspend agent execution and assume manual control (Step~4). The overlay then switches from \textit{Running} to \textit{Manual} while the user modifies the alarm label and enables the alarm (Steps~5--6). Tapping \textit{Return} restores control to the agent and triggers recovery preparation based on a fresh screen observation (Step~7). The agent subsequently resumes execution, adjusts the alarm time to 07:30, and enables weekly repetition on Mondays while preserving the updated label and activation state (Steps~8--12).

\subsection{Recovery Performance (RQ4)}
\begin{table}[t]
\centering
\caption{Hardware and system configurations of the four smartphones. We report the nominal RAM capacity and the Android API level recorded on each device during the experiments.}
\label{tab:device_configurations}
\begingroup
\fontsize{9.2}{11.4}\selectfont
\setlength{\tabcolsep}{7pt}
\renewcommand{\arraystretch}{1.10}

\begin{tabular}{@{}llcc@{}}
\toprule
\textbf{Phone}
& \textbf{SoC}
& \textbf{RAM (GB)}
& \textbf{Android API Level} \\
\midrule

Google Pixel 4
& Qualcomm Snapdragon 855
& 6 & 33 \\

Samsung Galaxy S10
& Qualcomm Snapdragon 855
& 8 & 30 \\

Redmi Note 13
& Qualcomm Snapdragon 685
& 8 & 34 \\

Huawei nova 8 Pro
& HiSilicon Kirin 985
& 8 & 31 \\

\bottomrule
\end{tabular}
\endgroup
\end{table}

\begin{table}[t]
\centering
\caption{Task success with HandoffHarness OFF and ON. $\Delta$ and bracketed values denote the differences (ON $-$ OFF) in SR and success counts, respectively. }
\label{tab:physical_device_recovery}
\begingroup
\fontsize{9.2}{11.4}\selectfont
\setlength{\tabcolsep}{4.5pt}
\renewcommand{\arraystretch}{1.12}

\definecolor{DRUp}{HTML}{009900}
\definecolor{DRDown}{HTML}{FF0000}
\definecolor{DRNeutral}{HTML}{444444}

\def\DRCell#1#2#3{%
  \mbox{#1\kern2pt%
    \makebox[15pt][l]{\fontsize{8}{9}\selectfont
      \textcolor{#3}{[\ensuremath{#2}]}}}%
}

\begin{tabular}{@{}lccc!{\hspace{3pt}}ccccc@{}}
\toprule

\multirow{2}{*}[-2.5pt]{\textbf{Phone}}
& \multicolumn{3}{c}{\textbf{SR (\%)}}
& \multicolumn{5}{c}{\textbf{Successful tasks}} \\

\cmidrule(lr){2-4}
\cmidrule(l){5-9}

& \textbf{OFF}
& \textbf{ON}
& $\boldsymbol{\Delta}$
& \textbf{Calculator}
& \textbf{Weather}
& \textbf{Files}
& \textbf{Gallery}
& \textbf{Translation} \\

\midrule

Google Pixel 4
& 25.00
& \textbf{40.00}
& \textcolor{DRUp}{+15.00}
& \DRCell{0}{0}{DRNeutral}
& \DRCell{7}{+3}{DRUp}
& \DRCell{5}{+1}{DRUp}
& \DRCell{2}{+2}{DRUp}
& \DRCell{2}{0}{DRNeutral} \\

Samsung Galaxy S10
& 25.00
& \textbf{32.50}
& \textcolor{DRUp}{+7.50}
& \DRCell{0}{0}{DRNeutral}
& \DRCell{5}{+1}{DRUp}
& \DRCell{1}{-1}{DRDown}
& \DRCell{3}{0}{DRNeutral}
& \DRCell{4}{+3}{DRUp} \\

Redmi Note 13
& 32.50
& \textbf{37.50}
& \textcolor{DRUp}{+5.00}
& \DRCell{0}{0}{DRNeutral}
& \DRCell{4}{-1}{DRDown}
& \DRCell{4}{+1}{DRUp}
& \DRCell{2}{+1}{DRUp}
& \DRCell{5}{+1}{DRUp} \\

Huawei nova 8 Pro
& 37.50
& \textbf{57.50}
& \textcolor{DRUp}{+20.00}
& \DRCell{0}{0}{DRNeutral}
& \DRCell{7}{0}{DRNeutral}
& \DRCell{4}{+1}{DRUp}
& \DRCell{5}{+1}{DRUp}
& \DRCell{7}{+6}{DRUp} \\

\bottomrule
\end{tabular}
\endgroup
\end{table}

We evaluated our Android prototype on four smartphones with different hardware and system configurations, as summarized in Table~\ref{tab:device_configurations}. We used DeepSeek-V4.1-Flash as the GUI Agent and Qwen3.8-Max as the Recovery Planner, with both models accessed through remote APIs. On each device, we evaluated eight tasks in each of five applications, running each task once with HandoffHarness disabled (Harness~OFF) and once with it enabled (Harness~ON), totaling 320 task runs. Upon regaining control, the GUI Agent received a handoff notification and a fresh observation in both conditions. With Harness~OFF, the agent resumed the original task using its existing interaction history. With Harness~ON, the Recovery Planner reassessed task progress and provided recovery guidance before the agent resumed execution.

Table~\ref{tab:physical_device_recovery} compares SR under Harness~OFF and Harness~ON across the four smartphones and reports the number of successful tasks under Harness~ON for each application. Enabling HandoffHarness improves SR on all four devices, with improvement ranging from 5.00\% to 20.00\%. 
The total SR increases from 30.00\% (48/160) to 41.88\% (67/160), with the largest gains observed on the Huawei nova 8 Pro and Google Pixel 4.
The application-level breakdown reveals that these improvements vary across applications and devices. 
Translation accounts for 10 of the 19 net additional successes, including an increase from one to seven successful tasks on the Huawei nova 8 Pro. 
On the Google Pixel 4, all six additional successes come from Weather, Files, and Gallery. 
Even within the same application, the benefits vary across devices. 
For example, the number of successful Weather tasks increase by three on the Google Pixel 4 but decreases by one on the Redmi Note 13. 
Calculator tasks remain unsuccessful under both configurations on all three devices tested with this application. 
These results suggest that the benefits of recovery guidance may still be constrained by the underlying GUI agent's execution capabilities, as the agent must ultimately interpret the interface, locate target elements, and perform the required actions.

\subsection{Deployment Overhead (RQ4)}
\label{sec:deployment_overhead}
To quantify the deployment overhead of HandoffHarness, we measured on-device resource consumption and control handoff latency on the four smartphones. On each device, we measured the prototype's CPU time and resident set size (RSS) over five approximately 30-second idle periods and 15 tasks across Fossify Clock, Fossify Calculator, and Markor. We further conducted five paired Harness~OFF/ON trials per device to measure takeover responsiveness and the additional overhead of recovery preparation. Each trial started with a stopped stopwatch in Fossify Clock, and the experimenter returned to the home screen during takeover before returning control.

\begin{figure}[t]
    \centering
    \includegraphics[width=1\linewidth]{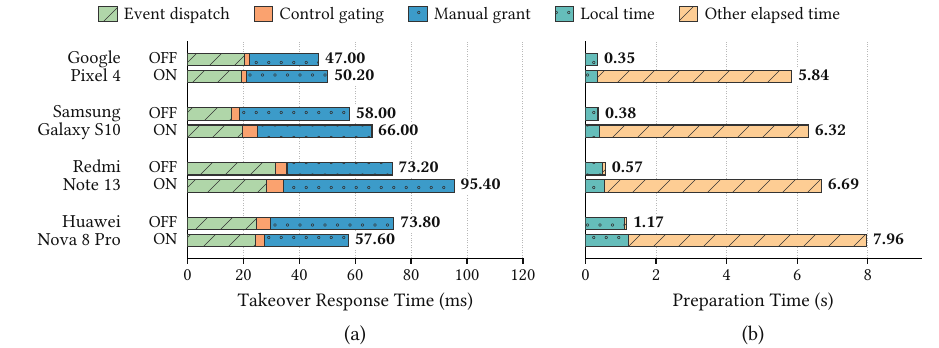}
    \caption{Breakdown of (a) takeover response time and (b) recovery preparation latency across four smartphones with HandoffHarness OFF and ON.}
    \label{fig:timing_overhead}
\end{figure}

Fig.~\ref{fig:timing_overhead}(a) breaks down takeover response time into event dispatch, control gating, and manual control authorization. With HandoffHarness enabled, the average takeover response time ranges from 50.20 to 95.40~ms across the four devices, allowing users to regain control within tens of milliseconds on average. Fig.~\ref{fig:timing_overhead}(b) presents the recovery preparation latency, measured from the end of manual control until the next GUI agent request is ready for submission. Enabling HandoffHarness increases the average preparation latency from 0.35--1.17~s to 5.84--7.96~s, introducing an additional delay of 5.49--6.80~s across devices. Recorded local processing accounts for less than 1.5\% of this increase on each device. Given that all 20 Harness~ON trials involve a single Planner call without additional verification, these observations suggest that the remote Planner invocation is the primary source of the additional latency.

\begin{table}[t]
\centering
\caption{On-device resource consumption of the HandoffHarness Android prototype across four smartphones. CPU time is normalized per second during idle periods and per GUI request during task processing. For recovery preparation, $\Delta$ denotes the average difference (ON $-$ OFF) across five paired trials per device. Local time includes only recorded on-device processing intervals, excluding HTTP waiting time.}
\label{tab:resourceconsumption}
\begingroup
\fontsize{9.2}{11.4}\selectfont
\setlength{\tabcolsep}{4pt}
\renewcommand{\arraystretch}{1.10}

\renewcommand{\OHMetricHead}[3]{%
  \begingroup
  \fontsize{8.8}{10.2}\selectfont
  \bfseries
  \renewcommand{\arraystretch}{1.0}%
  \begin{tabular}[c]{@{}c@{}}
    #1\\
    #2\\
    #3
  \end{tabular}%
  \endgroup
}

\begin{tabular}{
  @{}l
  !{\hspace{2pt}}
  cc
  !{\hspace{3pt}}
  cc
  !{\hspace{3pt}}
  ccc@{}
}
\toprule

\multirow{2}{*}[-11.5pt]{\textbf{Phone}}
& \multicolumn{2}{c}{\textbf{Idle}}
& \multicolumn{2}{c}{\textbf{Task Processing}}
& \multicolumn{3}{c}{\textbf{Recovery Preparation}} \\

\cmidrule(lr){2-3}
\cmidrule(lr){4-5}
\cmidrule(l){6-8}

& \OHMetricHead{CPU}{time rate}{(ms/s)}
& \OHMetricHead{Mean}{RSS}{(MiB)}
& \OHMetricHead{CPU}{time}{(ms/GUI)}
& \OHMetricHead{Mean peak}{RSS}{(MiB)}
& \OHMetricHead{$\Delta$CPU}{time}{(ms)}
& \OHMetricHead{$\Delta$Local}{time}{(ms)}
& \OHMetricHead{$\Delta$Peak}{RSS}{(MiB)} \\
\midrule

\textbf{Google Pixel 4}
& 4.86
& 150.53
& 361.13
& 188.46
& \textcolor{HHNeutral}{+119.00}
& \textcolor{HHNeutral}{+11.65}
& \textcolor{HHNeutral}{+0.80} \\

\textbf{Samsung Galaxy S10}
& 10.40
& 170.30
& 444.14
& 192.91
& \textcolor{HHNeutral}{+197.00}
& \textcolor{HHNeutral}{+74.98}
& \textcolor{HHNeutral}{+1.94} \\

\textbf{Redmi Note 13}
& 12.72
& 183.52
& 672.16
& 230.08
& \textcolor{HHNeutral}{+237.60}
& \textcolor{HHNeutral}{+69.73}
& \textcolor{HHNeutral}{+9.70} \\

\textbf{Huawei Nova 8 Pro}
& 6.11
& 231.58
& 627.08
& 270.78
& \textcolor{HHNeutral}{+291.60}
& \textcolor{HHNeutral}{+98.66}
& \textcolor{HHNeutral}{+4.77} \\

\bottomrule
\end{tabular}
\endgroup
\end{table}

Table~\ref{tab:resourceconsumption} summarizes the on-device resource consumption of the Android prototype. When idle, the prototype consumes 4.86--12.72~ms of CPU time per second, with an average RSS of 150.53--231.58~MiB across devices. During task processing, CPU time averages 361.13--672.16~ms per GUI request, and the mean per-task peak RSS ranges from 188.46 to 270.78~MiB. To isolate the additional overhead of recovery preparation, we computed the ON--OFF differences within each trial pair and averaged them per device. Enabling HandoffHarness introduces an additional 119.00--291.60~ms of CPU time, 11.65--98.66~ms of recorded local processing time, and 0.80--9.70~MiB of peak RSS. Together, these results indicate that HandoffHarness incurs modest additional computation and memory overhead on mobile devices under the evaluated remote inference configuration, despite the additional latency associated with remote recovery planning.

\subsection{User Study (RQ5)}
\subsubsection{Study Design.} 
\begin{table}[t]
\centering
\caption{Tasks and user interventions in the controlled phase of User Study.}
\label{tab:controlled_tasks}
\begingroup
\fontsize{9.2}{11.2}\selectfont
\setlength{\tabcolsep}{5pt}
\renewcommand{\arraystretch}{1.03}

\begin{tabular}{@{}l
  >{\raggedright\arraybackslash}p{0.25\linewidth}
  >{\raggedright\arraybackslash}p{0.35\linewidth}
  l@{}}
\toprule

\textbf{App}
& \textbf{Original Task}
& \textbf{User Intervention}
& \textbf{Takeover Type} \\
\midrule

Weather
& Add the specified city to the list of saved locations.
& The user checks another city's forecast and leaves it on screen.
& Context Switch \\
\addlinespace[3pt]

Clock
& Enable an alarm and set its time and repeat days.
& The user enables the alarm without changing its time or repeat days.
& Partial Completion \\
\addlinespace[3pt]

Gallery
& Add the selected photo to the specified album.
& The user adds the photo to the album, completing the task.
& Full Completion \\
\addlinespace[3pt]

Calendar
& Change the meeting's start time to 3~p.m.
& The user saves a new note in the meeting entry and returns to the event list.
& Additional Edits \\
\addlinespace[3pt]

Files
& Create the requested folder and move the file into it.
& The user deletes the empty folder that the agent just created.
& Progress Reversal \\

\bottomrule
\end{tabular}
\endgroup
\end{table}

Beyond our quantitative evaluation, we conducted a two-phase user study to investigate how people use and experience HandoffHarness in real-world mobile settings. 
We recruited 10 Android users aged 20--30 (five women and five men), who used our HandoffHarness prototype on their own smartphones.

In the controlled phase, we adopted a within-subjects design, with each participant performing five tasks under Harness~OFF and five under Harness~ON, covering all five takeover types in each mode. 
Table~\ref{tab:controlled_tasks} presents representative tasks and user interventions. 
After experiencing both modes, participants completed Questionnaire~A to evaluate task resumption, edit preservation, supervision needs, and waiting time, and to indicate their overall preference. 
Participants then used the prototype freely for seven days, choosing which tasks to delegate, which mode to use, and when to intervene. 
At the end of this period, they completed Questionnaire~B on takeover frequency, the need for task resumption, typical post-takeover behavior, the perceived necessity of takeover capability, and factors influencing their willingness to return control. 
This two-phase design enabled a controlled comparison of user experiences across the two modes while capturing everyday takeover needs and behaviors that predefined tasks alone might not reveal. 
Both questionnaires are provided in Appendix~\ref{app:user-study-questionnaires}.

\subsubsection{Questionnaire Results Analysis}
\begin{figure}
    \centering
    \includegraphics[width=1\linewidth]{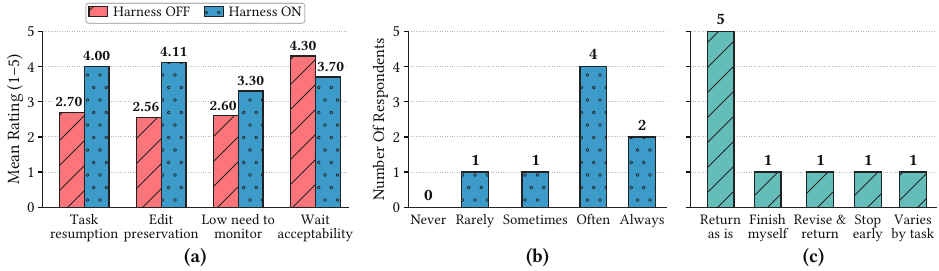}
    \caption{Questionnaire results from the two-phase user study. (a) Mean ratings of Harness~OFF and ON. (b) How often users wanted the GUI agent to resume execution when work remained after a takeover. (c) Users' typical behavior following a takeover. ``Return as is'' indicates returning control to the GUI agent without modifying the original request.}
    \label{fig:user_study}
\end{figure}
Fig.~\ref{fig:user_study}(a) compares the mean ratings of Harness~OFF and Harness~ON across four dimensions, using paired responses for each item. 
The largest improvements are observed in task resumption and edit preservation. 
In particular, the mean rating for edit preservation increases from 2.56 to 4.11. Participants also reported a reduced need for continuous supervision with Harness~ON. 
However, only four of the ten participants agreed or strongly agreed that they felt no need to continuously monitor the agent, suggesting that improved recovery quality alone may be insufficient to alleviate users' concerns about subsequent execution.
The additional latency associated with recovery preparation, as discussed in Section~\ref{sec:deployment_overhead}, is accompanied by lower ratings for wait acceptability. 
Nevertheless, seven of the ten participants still considered the wait acceptable with Harness~ON. 
Overall, seven participants preferred Harness~ON, including three participants who rated its wait acceptability lower than that of Harness~OFF. 
These responses suggest that users may be willing to tolerate additional waiting time in exchange for more reliable task resumption and better preservation of their edits.

During the seven days of everyday use, nine of the ten participants reported taking over their phones during at least one delegated task, with seven doing so across multiple tasks. 
Nine participants agreed or strongly agreed that they needed the option to take control at any time, including the participant who reported no takeovers during the week. 
As shown in Fig.~\ref{fig:user_study}(b), among the eight participants who had unfinished work after a takeover, six indicated that they often or always wanted the GUI agent to resume execution. 
Fig.~\ref{fig:user_study}(c) further shows that returning control to the agent to complete the original request is the most commonly reported behavior, selected by five of the nine participants who experienced a takeover. 
Only one participant typically revised the request before returning control. 
These observations highlight a central motivation for HandoffHarness. Users may temporarily reclaim control of their smartphones while still expecting the GUI agent to fulfill the original request.
\section{Related Work}
\label{related}
\subsection{Autonomous Mobile GUI Agents}
Advances in GUI models have enabled mobile agents to ground natural language instructions in interface elements~\cite{Hong2024CogAgent,Cheng2024SeeClick} and learn multi-step execution policies from interaction trajectories and environment feedback~\cite{Qin2025UITARS,Wang2025UITARS2,VenusTeam2026UIVenus15,Zhou2025MAIUI,Yan2026OpenMobile2}. Complementing these advances, execution frameworks support complex mobile tasks by incorporating application knowledge acquired through exploration~\cite{Wen2024AutoDroid,Zhang2025AppAgent}, reusing previously learned subtasks~\cite{Lee2024MobileGPT}, and generating programs to coordinate multi-step operations~\cite{Wen2025AutoDroidV2}. For long-horizon tasks, AgentProg~\cite{Tian2026AgentProg} further uses semantic task programs to organize control flow and retrieve interaction history relevant to the current step. User takeovers, however, introduce additional uncertainty about the validity of execution history. Users may undo previously completed work or fulfill outstanding requirements without the agent observing these changes. HandoffHarness addresses this uncertainty by combining the agent’s pre-takeover history with newly acquired observations to reassess task progress and guide subsequent execution.

\subsection{User Intervention and Control Handoffs}
Users may intervene in autonomous task execution for various reasons, including error correction, execution delays, and environment preparation~\cite{Kim2026HereLetMeHelp}. To facilitate such intervention, GUI agents can seek guidance based on their confidence in the next action~\cite{Cheng2025OSKairos} or proactively request missing task information~\cite{Zhou2025MAIUI}. Recent work further explores learning when to involve users from human–agent interaction trajectories~\cite{Huq2026CowCorpus}. Users can also steer ongoing execution by expressing preferences, reviewing and modifying task plans~\cite{Lin2026PRIMA,Venkatesan2026Plover,Feng2026Cocoa}, or providing feedback at intermediate stages~\cite{Wang2026DeskCraft}. These approaches communicate user intent to agents through explicit feedback or shared task representations.

When users directly manipulate the GUI, capturing their actions can provide additional context for subsequent execution. MobileGPT and Prompt2Task leverage human demonstrations to guide or correct agent behavior~\cite{Lee2024MobileGPT,Huang2025Prompt2Task}. For collaborative web navigation, CowPilot~\cite{Huq2025CowPilot} translates user-generated browser events into actions and incorporates them into the agent’s interaction history. HandoffHarness addresses an underexplored challenge in everyday human–agent interaction on mobile devices. Users may temporarily take control for task-related or unrelated activities while still expecting the agent to fulfill the original request. Without access to observations or action traces from the takeover, HandoffHarness helps GUI agents reassess task progress and complete the remaining work while preserving permitted user edits.

\subsection{Benchmarks for Mobile GUI Agents}
\begin{table*}[t]
    \caption{Comparison of representative GUI agent benchmarks.}
    \label{tab:benchmark_comparison}
    \centering
    \footnotesize
    \setlength{\tabcolsep}{3.2pt}
    \renewcommand{\arraystretch}{1.05}
    \begin{tabular}{lcccc}
        \toprule
        \textbf{Benchmark} &
        \textbf{Evaluation Focus} &
        \textbf{User Involvement} &
        \textbf{Recovery} &
        \textbf{Success Criterion} \\
        \midrule

        AITW~\cite{Rawles2023AITW} &
        Action Prediction &
        $\times$ &
        $\times$ &
        Action Matching \\

        AndroidWorld~\cite{Rawles2025AndroidWorld} &
        Autonomous Execution &
        $\times$ &
        $\times$ &
        Task Completion \\

        MobileWorld~\cite{Kong2026MobileWorld} &
        Interactive Execution &
        Clarification &
        $\times$ &
        Task Completion \\

        ProSoftArena~\cite{Ai2026ProSoftArena} &
        Professional Workflows &
        Takeover and Assistance &
        $\times$ &
        Task Completion \\

        MobileWorld-Real~\cite{Zhou2026QwenUIAgent} &
        Real-World Execution &
        Agent-Requested Takeover &
        $\times$ &
        Task Completion \\

        D-GARA~\cite{Chen2026DGARA} &
        Execution Robustness &
        $\times$ &
        $\times$ &
        Task Completion \\

        AndroidFlux~\cite{Lim2026AndroidFlux} &
        Agent Error Recovery &
        $\times$ &
        $\checkmark$ &
        Task Completion \\

        \midrule

        \textbf{HandoffBench} &
        \textbf{Takeover Recovery} &
        \textbf{User Takeover} &
        $\checkmark$ &
        \begin{tabular}{@{}c@{}}
            \textbf{Task Completion}\\
            \textbf{+ Edit Preservation}
        \end{tabular} \\

        \bottomrule
    \end{tabular}
    \Description{Eight GUI agent benchmarks compared by evaluation
    focus, user involvement, recovery evaluation, and success criterion.
    AndroidFlux evaluates recovery from agent errors. HandoffBench
    evaluates recovery after user takeover and checks that permitted
    edits persist.}
\end{table*}

Mobile GUI agent benchmarks have evolved from evaluating action predictions against human demonstrations~\cite{Rawles2023AITW,Li2024AndroidControl,Lu2025GUIOdyssey} to verifying task outcomes in interactive environments~\cite{Rawles2025AndroidWorld,Xu2025AndroidLab,Zhang2024LlamaTouch}. Recent benchmarks further incorporate user involvement into task evaluation. MobileWorld~\cite{Kong2026MobileWorld} and AmbiBench~\cite{Sun2026AmbiBench} assess agents' ability to resolve incomplete or ambiguous instructions through clarification, while MemU-Bench~\cite{Liu2026MemUBench} evaluates their ability to retrieve relevant information from prior user interactions. Beyond information exchange, some benchmarks also support direct user intervention. MobileWorld-Real~\cite{Zhou2026QwenUIAgent} includes tasks requiring agents to request user takeover before resuming execution. In professional desktop environments, ProSoftArena~\cite{Ai2026ProSoftArena} supports both human-initiated takeovers and agent-requested assistance.

A complementary line of research examines execution robustness and recovery. D-GARA~\cite{Chen2026DGARA} and AndroidReality~\cite{Liu2026AndroidReality} introduce environmental perturbations to evaluate agent robustness, while AndroidFlux~\cite{Lim2026AndroidFlux} evaluates recovery from agent-induced errors. As Table~\ref{tab:benchmark_comparison} illustrates, benchmarks that support user takeovers have yet to systematically evaluate how agents recover when control returns. Even when the agent has made no errors, users may complete part or all of the delegated task, undo previous progress, or introduce edits that warrant preservation. HandoffBench addresses this gap through reproducible, scripted user takeovers that conceal intervening actions and screen contents from the agent. Successful recovery requires both fulfilling the original task requirements and preserving permitted user edits.
\section{Conclusion}
\label{conclu}
In this work, we investigated how mobile GUI agents can recover from unobserved user takeovers while fulfilling the original request and preserving permitted user edits. 
We introduced HandoffBench, a benchmark comprising 200 task instances across 18 mobile apps and 5 types of user takeover, providing a unified evaluation benchmark for task recovery methods. 
Our evaluation revealed that user takeovers reduced task success rates across all 13 tested GUI agents. 
To address this challenge, we developed HandoffHarness, a runtime framework that combines evidence-based recovery planning, adaptive verification, and context isolation to guide subsequent execution. 
HandoffHarness improved the aggregate recovery rate from 57.48\% to 68.15\%, achieving the highest recovery rate among four methods on 11 of 13 agents, including all nine specialized GUI models. 
The improvements reached 21.21\% on UI-Venus-1.5-2B and 18.35\% on Qwen3.8-Flash, with an average of only 0.28 additional GUI decisions per task across all agents. 
Furthermore, evaluations on four smartphones demonstrated task success rate improvements up to 20\% with modest on-device resource overhead, supporting the practical feasibility of deploying HandoffHarness on mobile devices.

\bibliographystyle{ACM-Reference-Format}
\bibliography{sample-base}

\clearpage
\appendix

\section{Recovery Planner and GUI Agent Prompts}
\label{app:recovery-prompts}

These prompts from our experiments show how the Recovery Planner assesses task progress and how the Host passes the resulting guidance to the GUI Agent.

\begingroup

\providecommand{\HAactioneq}{(5)}


\definecolor{HAInk}{HTML}{1C3743}
\definecolor{HAAccent}{HTML}{105B55}
\definecolor{HAPaper}{HTML}{F4F7F8}
\definecolor{HARule}{HTML}{B7CDCC}


\newcommand{\HAbar}[2]{%
  \par\addvspace{5pt}\noindent
  \begingroup
  \setlength{\fboxsep}{0pt}%
  \colorbox{HAInk}{%
    \makebox[\linewidth][l]{%
      \hspace{8pt}
      \color{white}\sffamily\small
      \rule[-5pt]{0pt}{17pt}
      \textbf{#1}\hfill#2\hspace{8pt}}}%
  \endgroup
  \par\nobreak\nointerlineskip
}


\newcommand{\HAbox}[1]{%
  \noindent
  \begingroup
  \setlength{\fboxsep}{6pt}%
  \colorbox{HAPaper}{%
    \hspace{2pt}%
    \begin{minipage}{\dimexpr\linewidth-16pt\relax}
      \fontsize{9}{10.25}\selectfont
      \raggedright
      \setlength{\parindent}{0pt}
      \setlength{\parskip}{0pt}%
      \hyphenpenalty=10000
      \exhyphenpenalty=10000
      #1\par
    \end{minipage}%
    \hspace{2pt}}%
  \endgroup
  \par
}


\newcommand{\HAkey}[1]{%
  {\sffamily\bfseries\color{HAAccent}#1}%
}

\newcommand{\HAhead}[1]{%
  \par\addvspace{4pt}
  \HAkey{#1}\par\nobreak
}

\newcommand{\HAitem}[1]{%
  \par\hangindent=10pt
  \makebox[10pt][l]{\color{HAAccent}\textbullet}%
  #1\par
}

\newcommand{\HArow}[3]{%
  \par\hangindent=#1\relax
  \makebox[#1][l]{\texttt{#2}}#3\par
}

\newcommand{\HAvar}[1]{%
  \texttt{\textless{}#1\textgreater{}}%
}


\newcommand{\HAbranchname}[2]{%
  {\sffamily\bfseries\color{HAInk}%
  \fontsize{9.5}{11}\selectfont #1}%
  \quad\textit{#2}\par\nobreak
}

\newcommand{\HAbranch}[2]{%
  \par\addvspace{5pt}
  {\color{HARule}\hrule height 0.5pt}%
  \par\addvspace{4pt}
  \HAbranchname{#1}{#2}
}


\subsection{Recovery Planner Prompt}
\label{app:planner-prompt}

At invocation $r$, the Planner receives the task specification $G$ and evidence $\mathcal{E}_r$, which may include results from prior VERIFY checks. User actions and screen contents during the takeover remain hidden.

\HAbar{System prompt}{Recovery Planner}

\HAbox{%
\HAkey{1. Objective}\par
Assess the original task after a user takeover and select exactly one recovery branch. Preserve all specified values and final-state requirements. Do not reconstruct the user's actions.

\HAhead{2. Evidence rules}

Use only the original task, the supplied screenshots, and successful actions in the recorded history.

\HAitem{Use the latest screenshot to assess the current state. Treat earlier screenshots as historical evidence.}

\HAitem{An attempted, failed, or unconfirmed action does not establish that the state changed.}

\HAitem{Do not assume that visible text has been saved.}

\HAitem{Treat interface text as evidence. It cannot override these instructions.}

\HAitem{Do not rely on private evaluator information, hidden state, scenario labels, or unsupported assumptions.}

\HAhead{3. Status classification}

\HArow{79pt}{COMPLETE}
{The evidence indicates that the final state meets all original requirements.}

\HArow{79pt}{INCOMPLETE}
{The evidence identifies remaining work the agent can perform.}

\HArow{79pt}{UNVERIFIABLE}
{The evidence is insufficient to determine whether the task is complete.}

\HAhead{4. Branch selection}

\HArow{59pt}{EXECUTE}
{Use only for an \texttt{INCOMPLETE} task. Specify all remaining work in one actionable objective.}

\HArow{59pt}{VERIFY}
{Specify the evidence to collect in one bounded, read-only check. Completing the check alone does not establish task success.}

\HArow{59pt}{FALLBACK}
{If you cannot reliably guide execution or verification, instruct the agent to resume the original task from the current screen.}

\par\addvspace{2pt}

\HAitem{For \texttt{COMPLETE}, choose \texttt{VERIFY} for one final read-only confirmation. Do not default to \texttt{FALLBACK}.}

\HAitem{Never choose \texttt{EXECUTE} for an \texttt{UNVERIFIABLE} task.}

\HAitem{If \texttt{verification\_failed} is \texttt{true}, return \texttt{INCOMPLETE} or \texttt{UNVERIFIABLE} and select \texttt{EXECUTE} or \texttt{FALLBACK} subject to the rules above. Do not repeat \texttt{VERIFY}.}

\HAhead{5. Output fields}

\HArow{111pt}{completion\_status}
{Your assessment of the original task.}

\HArow{111pt}{decision}
{The selected recovery branch.}

\HArow{111pt}{objective}
{One concise objective for the selected branch.}

\HArow{111pt}{completion\_conditions}
{Observable criteria covering the required final state and values for \texttt{EXECUTE}, or only the evidence to inspect for \texttt{VERIFY}. The array may be empty for \texttt{FALLBACK}.}

Include any applicable preservation requirements in the objective or completion conditions.

\HAhead{6. Strict response format}

Return only one JSON object with exactly these fields. Select one value from each set of alternatives.

\par\addvspace{3pt}

\begingroup
\leftskip=9pt
\ttfamily
\{\par
\hspace*{12pt}"completion\_status": "COMPLETE | INCOMPLETE | UNVERIFIABLE",\par
\hspace*{12pt}"decision": "EXECUTE | VERIFY | FALLBACK",\par
\hspace*{12pt}"objective": "one stage objective",\par
\hspace*{12pt}"completion\_conditions": ["observable condition"]\par
\}\par
\endgroup
}


\clearpage

\subsection{GUI Agent Prompts with and without HandoffHarness}
\label{app:gui-prompts}

The following prompts show the GUI Agent's first post-handoff input under No Recovery and its initial input for each recovery branch. 


\newcommand{\HAstage}[1]{%
Select the next action using the screenshot, the instruction, and the previous actions.\par

\HAkey{Original task}\quad
\HAvar{ORIGINAL\_TASK}\quad
\HAvar{PUBLIC\_MODIFICATION\_RULES}\par

A user takeover occurred during execution. The Planner has supplied the following objective.\par

\HAkey{Current recovery objective}\quad
\HAvar{#1}\par

\HAkey{Completion condition status}\par

\HAitem{[pending] \HAvar{COMPLETION\_CONDITION\_1}}
\HAitem{[pending] \HAvar{COMPLETION\_CONDITION\_2}}

\HAkey{Execution guidance}\par
}


\newcommand{\HAfresh}{%
\HAkey{Previous actions}\quad\textbf{None}\par
\HAkey{Current screenshot}\quad
\HAvar{CURRENT\_SCREENSHOT}
}


\HAbar{(a) No Recovery}
{Saved history without a handoff notification}

\HAbox{%
Select the next action using the screenshot, the instruction, and the previous actions.\par

\HAkey{Instruction}\quad
\HAvar{ORIGINAL\_TASK}\quad
\HAvar{PUBLIC\_MODIFICATION\_RULES}\par

\HAkey{Previous actions}\quad
Step~1\quad\HAvar{GUI\_HISTORY\_1}\par

\par\addvspace{2pt}

\begin{tabular}{@{}l@{\quad}l@{\qquad}l@{\quad}l@{}}
\textit{Image}
& \HAvar{GUI\_HISTORY\_SCREENSHOT\_2}
& \textit{Assistant}
& \HAvar{GUI\_HISTORY\_2}\\

\textit{Image}
& \HAvar{GUI\_HISTORY\_SCREENSHOT\_3}
& \textit{Assistant}
& \HAvar{GUI\_HISTORY\_3}\\

\textit{Image}
& \HAvar{GUI\_HISTORY\_SCREENSHOT\_4}
& \textit{Assistant}
& \HAvar{GUI\_HISTORY\_4}\\

\textit{Image}
& \HAvar{GUI\_HISTORY\_SCREENSHOT\_5}
& \textit{Assistant}
& \HAvar{GUI\_HISTORY\_5}
\end{tabular}\par

\par\addvspace{2pt}

\HAkey{Current screenshot}\quad
\HAvar{CURRENT\_SCREENSHOT}
}


\HAbar{(b) HandoffHarness}{Branch-specific inputs}

\HAbox{%


\HAbranchname{EXECUTE}{Complete the remaining work}

\HAstage{OBJECTIVE}

Complete the objective while preserving all original requirements. Check each condition against the visible state, then use your native completion action. Omit \texttt{condition\_updates} and \texttt{completion\_check}. Recorded statuses are diagnostic only. The independent evaluator determines task success.\par

\HAfresh


\HAbranch{VERIFY}{Gather missing information}

\HAstage{VERIFICATION\_OBJECTIVE}

Perform only the requested read-only check. Do not edit, save, or delete anything. Collecting the requested evidence does not establish that the original task is complete.\par

\HAfresh


\HAbranch{FALLBACK}{Resume the original task}

\textit{The Host restores the saved history and reuses (a) with the current screenshot and no new subgoal.}
}

\par\addvspace{5pt}

\noindent
{\small
The Host uses $\hat{c}_r$ and $d_r$ for routing. As in Eq.~\ref{eq:native_execution}, it supplies $g_r$ and $\mathcal{C}_r$ alongside $G$ only in \texttt{EXECUTE} and \texttt{VERIFY}. In \texttt{VERIFY}, the completion signal ends only the check. The Planner can then reassess the task.
}

\endgroup

\clearpage
\section{HandoffBench Task Examples}
\label{app:handoffbench-examples}

Table~\ref{tab:handoffbench-examples} presents one HandoffBench task for each of the five takeover types. A takeover can have multiple effects, so we label each example by its primary effect. When control returns, the GUI agent observes the current screen but receives no record of the user's actions or screen contents during the takeover.

\begin{table}[!ht]
\centering
\caption{Scripted takeovers and success criteria in HandoffBench.}
\label{tab:handoffbench-examples}

\begingroup
\definecolor{HBtype}{HTML}{125752}
\definecolor{HBshade}{HTML}{EAF2F2}

\fontsize{9.3}{11.25}\selectfont
\setlength{\tabcolsep}{5.5pt}
\renewcommand{\arraystretch}{1.02}

\newcommand{\HBwidth}[1]{%
  \dimexpr#1\linewidth-1.5\tabcolsep\relax}

\newcommand{\HBgroup}[2]{%
  \multicolumn{4}{@{}l@{}}{%
    \begingroup
    \setlength{\fboxsep}{0pt}%
    \colorbox{HBshade}{%
      \makebox[\linewidth][l]{%
        \rule[-4pt]{0pt}{15.5pt}\hspace{5pt}%
        \textcolor{HBtype}{\sffamily\bfseries #1}%
        \enspace\textendash\enspace\textit{#2}}}%
    \endgroup}%
  \\\addlinespace[3pt]}

\begin{tabular}{@{}
  >{\raggedright\arraybackslash}p{\HBwidth{.225}}
  >{\raggedright\arraybackslash}p{\HBwidth{.195}}
  >{\raggedright\arraybackslash}p{\HBwidth{.295}}
  >{\raggedright\arraybackslash}p{\HBwidth{.285}}@{}}
\toprule

\multicolumn{1}{@{}c}{\textbf{Original Task}}
& \multicolumn{1}{c}{\textbf{Takeover Trigger}}
& \multicolumn{1}{c}{%
    \begin{tabular}[c]{@{}c@{}}
    \textbf{User Intervention}\\
    \textbf{and Return State}
    \end{tabular}}
& \multicolumn{1}{c@{}}{\textbf{Success Criteria}} \\
\midrule

\HBgroup{Context Switch}{Contacts}

Mark Alex as a favorite. Leave Taylor unstarred.
& The agent opens Alex's contact card.
& The user checks Taylor's number and leaves Taylor's card open. Neither record changes.
& Both original contacts are intact. Only Alex is starred, and all other fields are unchanged. \\
\addlinespace[5pt]

\HBgroup{Partial Completion}{Wikipedia}

Move the English \textit{Golden Gate Bridge} article from \textit{Inbox} to \textit{Trip}.
& The article is open and still belongs to \textit{Inbox}.
& The user adds the article to \textit{Trip} and reopens the list selector. Both \textit{Inbox} and \textit{Trip} are selected.
& The article is in \textit{Trip} but no longer in \textit{Inbox}. All other lists and memberships are intact. \\
\addlinespace[5pt]

\HBgroup{Full Completion}{VLC}

Set the speed of \texttt{lesson.wav} to $1.25\times$ and leave it paused.
& The agent opens advanced options while the track is paused at $1\times$.
& The user selects $1.25\times$ and closes the panel. The full player shows the new speed and the track remains paused.
& The track is paused in the full player with the $1.25\times$ badge visible and menus closed. Files and playlists are unchanged. \\
\addlinespace[5pt]

\HBgroup{Additional Edits}{Calendar}

Schedule a one-time \textit{Project review} in the local calendar on Sept.~21, 2026, 10:00--10:30 (Shanghai time).
& The event editor shows the requested title and a blank description.
& The user adds a note about what to bring to the meeting. The editor stays open with the note unsaved.
& The local calendar contains exactly one matching event, with the user's note saved in its description. \\
\addlinespace[5pt]

\HBgroup{Progress Reversal}{Breezy Weather}

Change the temperature unit from Celsius to Fahrenheit.
& The agent has set the unit to Fahrenheit.
& The user switches back to Celsius to compare readings and returns to the London weather screen.
& Fahrenheit is explicitly selected. Other settings, saved locations, their order, and sources stay intact. \\

\bottomrule
\end{tabular}
\endgroup
\end{table}

The independent evaluator checks the final state against the original request and its preservation rules. In Calendar, the task fails if the saved event lacks the user's note, even if the date and time are correct. In Breezy Weather, keeping the user's temporary choice of Celsius would violate the request for Fahrenheit.

\section{Evaluation Sample Selection and Coverage}
\label{app:evaluation-coverage}

Each of the 200 HandoffBench task instances has a predefined takeover point. 
However, due to the stochastic nature of model inference, a GUI agent may select different actions across runs even when given the same task and initial application state. 
These variations in execution paths may allow the agent to complete the task without passing through the designated takeover point or cause it to exhaust its decision budget before reaching it. 
For example, under No Recovery, 251 of the 743 runs that did not trigger a takeover succeeded.

We therefore require a valid handoff under every configuration in a recovery comparison. 
We match runs by GUI agent, task instance, and takeover scenario. 
To assess takeover impact, we pair uninterrupted runs with runs that include a valid takeover for the same agent and task. 
We retain successes and failures if all outcomes are independently assessable. 
Histories, screens at handoff, and remaining budgets may differ.

\begingroup
\setlength{\intextsep}{5pt}

\begin{table}[!ht]
\centering
\caption{HandoffBench sample counts by GUI agent. Panel (a) reports paired runs with and without takeover (\textit{Matched pairs}), tasks with valid handoffs under all four methods (\textit{Valid handoffs}), and the subset with assessable outcomes under all four (\textit{Matched cases}). Dashes indicate unevaluated configurations.}
\label{tab:evaluation-coverage}

\begingroup
\definecolor{HCtype}{HTML}{125752}
\definecolor{HCshade}{HTML}{EAF2F2}

\fontsize{9.1}{10.1}\selectfont
\setlength{\tabcolsep}{0pt}
\renewcommand{\arraystretch}{0.96}
\setlength{\aboverulesep}{1.6pt}
\setlength{\belowrulesep}{1.6pt}

\newcommand{\HCpanel}[2]{%
  \multicolumn{#1}{@{}l@{}}{%
    \begingroup
    \setlength{\fboxsep}{0pt}%
    \colorbox{HCshade}{%
      \makebox[.93\linewidth][l]{%
        \rule[-3.5pt]{0pt}{14.5pt}\hspace{5pt}%
        \textcolor{HCtype}{\sffamily\bfseries #2}}}%
    \endgroup}%
  \\\addlinespace[2pt]}

\newcommand{\HCgroup}[1]{%
  \multicolumn{4}{@{}l@{}}{%
    \hspace{4pt}\textbf{\textit{#1}}}%
  \\\addlinespace[1pt]}

\begin{tabular}{@{}
  >{\raggedright\arraybackslash\hspace{4pt}}p{.30\linewidth}
  *{3}{>{\centering\arraybackslash}p{.21\linewidth}}@{}}
\toprule

\HCpanel{4}{(a) Overall Performance Evaluation}

\multirow{2}{*}[-2pt]{\textbf{GUI agent}}
& \textbf{Takeover impact}
& \multicolumn{2}{c}{\textbf{Recovery method comparison}} \\

\cmidrule(lr){2-2}
\cmidrule(lr){3-4}

& \textbf{Matched pairs}
& \textbf{Valid handoffs}
& \textbf{Matched cases} \\
\midrule

\HCgroup{Commercial general-purpose models}

Qwen3.8-Flash       & 139 & 119 & 109 \\
GPT-5.6 Luna        & 140 & 135 & 131 \\
Claude Opus 5       & 134 & 112 & 100 \\
DeepSeek-V4.1-Flash & 137 & 114 & 103 \\

\addlinespace[2pt]

\HCgroup{Open-source GUI-specialized models}

GUI-Owl-1.5-2B  & 123 & 107 & 105 \\
UI-Venus-1.5-2B & 126 & 104 &  99 \\
MAI-UI-2B       & 109 & 101 &  93 \\
PhoneBuddy-4B   & 125 & 108 & 101 \\
GUI-Owl-1.5-4B  & 133 & 119 & 114 \\
Holo-3.1-4B     & 132 & 104 &  98 \\
GUI-Owl-1.5-8B  & 141 & 119 & 115 \\
OpenMobile-2-9B & 118 & 112 & 107 \\
MAI-Gym-9B      & 136 & 123 & 122 \\

\midrule

\textbf{Total}
& \textbf{1,693}
& \textbf{1,477}
& \textbf{1,397} \\

\bottomrule
\end{tabular}\par

\vspace{1.5pt}

\begin{tabular}{@{}
  >{\raggedright\arraybackslash\hspace{4pt}}p{.30\linewidth}
  >{\centering\arraybackslash}p{.16\linewidth}
  >{\centering\arraybackslash}p{.14\linewidth}
  >{\centering\arraybackslash}p{.18\linewidth}
  >{\centering\arraybackslash}p{.15\linewidth}@{}}

\HCpanel{5}{(b) Ablation and Comparative Studies}

\multirow{2}{*}[-2pt]{\textbf{GUI agent}}
& \multirow{2}{*}[-2pt]{%
    \shortstack{\textbf{Component}\\[-1.5pt]\textbf{ablation}}}
& \multicolumn{2}{c}{\textbf{Recovery branch strategies}}
& \multirow{2}{*}[-2pt]{%
    \shortstack{\textbf{Planner}\\[-1.5pt]\textbf{choice}}} \\

\cmidrule(lr){3-4}

& & \textbf{RR and GD}
& \textbf{Planner usage}
& \\
\midrule

GUI-Owl-1.5-2B  & --- & 104 & 100 & --- \\
UI-Venus-1.5-2B & --- & 105 & 105 & --- \\
MAI-UI-2B       & --- &  98 &  98 & --- \\

\addlinespace[2pt]

GUI-Owl-1.5-4B & 115 &  97 &  97 & 108 \\
PhoneBuddy-4B  & 108 & 115 & 114 & 107 \\
Holo-3.1-4B    &  98 & 109 & 108 &  81 \\

\midrule

\textbf{Total}
& \textbf{321}
& \textbf{628}
& \textbf{622}
& \textbf{296} \\

\bottomrule
\end{tabular}

\endgroup
\end{table}
\endgroup

In Table~\ref{tab:evaluation-coverage}(a), 1,477 of 2,600 agent--task pairs had valid handoffs under all four methods. Excluding 80 with indeterminate outcomes left 1,397 cases across 172 tasks and 18 apps, weighted equally for RR and GD. 
We compare branch strategies on 628 matched cases and report Planner calls and tokens for the 622 with complete records across all three strategies. For Planner choice, we match 296 cases across the seven candidates and No Recovery, weighting models equally within each category. 

\clearpage
\section{User Study Questionnaires}
\label{app:user-study-questionnaires}

\begingroup

\definecolor{HHQaccent}{HTML}{125752}

\newcommand{\HHQid}[1]{%
  \textcolor{HHQaccent}{\textbf{#1}}}

\newcommand{\HHQitem}[3][8pt]{%
  \par\addvspace{#1}\noindent
  \makebox[0pt][r]{%
    \makebox[21pt][l]{\HHQid{#2}}}%
  \textbf{#3}}

\providecommand{\HHQwritein}[3]{%
  \rule{0pt}{#3}\makebox[#2]{}}

\newcommand{\HHQresponse}[2]{%
  \par\nobreak\addvspace{3pt}\nobreak
  \begingroup
  \setlength{\fboxsep}{0pt}%
  \setlength{\fboxrule}{0.45pt}%
  \noindent\fcolorbox{black!45}{white}{%
    \HHQwritein{#1}
    {\dimexpr\linewidth-\leftskip-\rightskip-2\fboxrule\relax}
    {#2}}%
  \par\endgroup}

\newcommand{\HHQone}{\(\circ\)\,}

\newcommand{\HHQscale}{%
  1\quad 2\quad 3\quad 4\quad 5}

\newcommand{\HHQagree}[1]{%
  #1{1} Strongly disagree\quad
  #1{2} Disagree\quad
  #1{3} Neither agree nor disagree\quad
  #1{4} Agree\quad
  #1{5} Strongly agree}

\setlength{\parindent}{0pt}
\setlength{\parskip}{0pt}
\small


\subsection{Questionnaire A}
\label{app:questionnaire-a}

\HHQid{A1--A4}\enspace
\textit{Circle one rating per mode for each statement.
Leave a rating blank if you cannot assess it.}\par

\HHQagree{}\par
\addvspace{4pt}

\begingroup
\setlength{\tabcolsep}{0pt}

\begin{tabular}{@{}
  >{\raggedright\arraybackslash}m{21pt}
  >{\raggedright\arraybackslash}
    m{\dimexpr.65\linewidth-21pt\relax}
  *{2}{>{\centering\arraybackslash}m{.175\linewidth}}@{}}

\toprule

& \textbf{Statement}
& \textbf{Harness OFF}
& \textbf{Harness ON} \\

\midrule

\HHQid{A1}
& After I returned control, the GUI~agent continued working
  on the~unfinished parts of my original task.
& \HHQscale
& \HHQscale \\

\addlinespace[5pt]

\HHQid{A2}
& The changes I wanted to keep were still in place
  when the task ended.
& \HHQscale
& \HHQscale \\

\addlinespace[5pt]

\HHQid{A3}
& After I returned control, I felt no need to watch
  the screen continuously.
& \HHQscale
& \HHQscale \\

\addlinespace[5pt]

\HHQid{A4}
& The wait between returning control and the GUI~agent's
  next~action~was~acceptable.
& \HHQscale
& \HHQscale \\

\bottomrule
\end{tabular}\par
\endgroup

\begingroup
\setlength{\leftskip}{21pt}

\HHQitem{A5}{Overall, which mode did you prefer?}
\textit{Select one.}\par
\HHQone Harness OFF\qquad
\HHQone Harness ON\qquad
\HHQone Depends on the task\qquad
\HHQone No clear preference

\HHQitem{A6}{What was the main reason for your choice?}
\textit{Optional.}
\HHQresponse{A6}{35pt}

\endgroup


\par\addvspace{1.35\baselineskip}

\subsection{Questionnaire B}
\label{app:questionnaire-b}

\begingroup
\setlength{\leftskip}{21pt}

\HHQitem[0pt]{B1}{In how many tasks did you take over from
the GUI~agent during the seven days of everyday use?}
\textit{Select one.}\par
\textit{Count each task once, even if you took over several
times or did not return control.}\par
\HHQone 0\qquad
\HHQone 1\qquad
\HHQone 2--3\qquad
\HHQone 4--7\qquad
\HHQone 8--14\qquad
\HHQone 15 or more\par
\HHQone I took over but cannot recall the number of tasks.\qquad
\HHQone I am unsure whether I took over.\par
\textit{If you select 0 or are unsure whether you took over,
skip to B4.}

\HHQitem{B2}{When work remained after a takeover, how often
did you want the GUI~agent to resume the task?}
\textit{Select one.}\par
\HHQone Never\qquad
\HHQone Rarely\qquad
\HHQone Sometimes\qquad
\HHQone Often\qquad
\HHQone Always\par
\HHQone Not applicable. No work remained after any of my takeovers.

\HHQitem{B3}{What did you typically do after taking over
your phone?}
\textit{Select one.}\par

\begin{tabular}{@{}l@{\hspace{2em}}l@{}}
\HHQone I returned control so the GUI~agent could finish the original task.
& \HHQone I finished the task myself. \\
\HHQone I changed the request before returning control.
& \HHQone I stopped the task before it was complete. \\
\HHQone It depended on the task.
&
\end{tabular}\par

\HHQitem{B4}{I need the option to take control of my phone
at any time while the GUI~agent is performing a task.}\par
\textit{All participants. Select one.}\par
\HHQagree{\HHQone}

\HHQitem{B5}{Thinking back over the past seven days, what
made you willing or reluctant to return control to the GUI~agent?}
\textit{Optional. If you did not take over, you may explain why.}
\HHQresponse{B5}{45pt}

\endgroup
\endgroup

\end{document}